\documentclass{article}

\PassOptionsToPackage{numbers, sort&compress}{natbib}
\usepackage[preprint]{neurips_2026}

\usepackage[utf8]{inputenc}
\usepackage[T1]{fontenc}
\usepackage[hyperfootnotes=false]{hyperref}
\usepackage{url}
\usepackage{booktabs}
\usepackage{amsmath}
\usepackage{amsfonts}
\usepackage{amssymb}
\usepackage{pifont}
\usepackage{nicefrac}
\usepackage{microtype}
\usepackage{xcolor}
\usepackage{graphicx}
\usepackage{subcaption}
\usepackage{enumitem}
\usepackage{array}

\makeatletter
\renewcommand{\@noticestring}{Accepted at ICLR 2027.}

\makeatother

\hypersetup{hidelinks,
  pdfauthor={Dingcheng Duan, Haoyang Liu, Weichen Zhou, Kaijie Zhu, Yilin Xia, Nuno Vasconcelos, Yijiang Li},
  pdftitle={In Search of Lost Consistency in Dataset Distillation}}

\title{In Search of Lost Consistency in Dataset Distillation}

\newcommand{\suitmark}[1]{%
  \ooalign{\phantom{$\scriptstyle\spadesuit$}\cr
           \hfil\raisebox{-.6pt}{\footnotesize\ding{#1}}\hfil\cr}}
\newcommand{\ucsdmark}{\suitmark{171}}
\newcommand{\uiucmark}{\suitmark{170}}
\newcommand{\toyamamark}{\suitmark{169}}
\newcommand{\ucsbmark}{\suitmark{168}}

\author{%
  \textbf{Dingcheng Duan}$^{* \ucsdmark}$\quad
  \textbf{Haoyang Liu}$^{* \uiucmark}$\quad
  \textbf{Weichen Zhou}$^{\toyamamark}$\quad
  \textbf{Kaijie Zhu}$^{\ucsbmark}$\\
  \textbf{Yilin Xia}$^{\uiucmark}$\quad
  \textbf{Nuno Vasconcelos}$^{\ucsdmark}$\quad
  \textbf{Yijiang Li}$^{\ucsdmark \dagger}$
  \\[4pt]
  {\normalfont
    $^{\ucsdmark}$UC San Diego \quad
    $^{\uiucmark}$University of Illinois Urbana-Champaign}\\
  {\normalfont
    $^{\toyamamark}$University of Toyama \quad
    $^{\ucsbmark}$University of California, Santa Barbara}\\[3pt]
  {\normalfont\texttt{\{yijiangli, nuno\}@ucsd.edu, hl57@illinois.edu}}
}

\begin{document}

\maketitle
\suppressfloats[t]
\renewcommand{\thefootnote}{}
\footnotetext{\llap{$^{*}$}Dingcheng Duan and Haoyang Liu contributed equally.\quad $^{\dagger}$Yijiang Li led the project.}
\renewcommand{\thefootnote}{\arabic{footnote}}

\begin{abstract}
Dataset Distillation (DD) condenses large datasets into compact synthetic ones, promising comparable performance at a fraction of the training cost. This would make hyperparameter optimization and neural architecture search feasible even for increasingly large foundation models. Recent DD methods report impressive accuracy, yet a critical question remains: \textit{Does dataset distillation truly deliver on its promises?} We argue that accuracy alone is insufficient; equally crucial is consistency, the extent to which distilled data rank hyperparameters or architectures as the full dataset does. To study this, we introduce the \textit{Dataset Distillation Testbed} (\textit{DataDistillBed}), which spans 13 DD methods, five datasets up to \mbox{ImageNet-1K}, and diverse hyperparameter configurations and convolutional architectures. Our results show that DD delivers on its promises only in part. At matched training budgets, distilled data do not yet replace the full dataset. As proxies for search, however, they rank training hyperparameters largely as the full dataset does (median Spearman correlation 0.83 at 50 images per class), though architectures less faithfully (0.52). Case studies that use DD to retrace the design of ConvNeXt and EfficientNet show its practicality and limitations. We further analyze how consistency relates to accuracy, compression ratio, training cost, and individual hyperparameters. Building on these findings, we design a search strategy that uses distilled data as a cheap first stage and matches the strongest full-data baselines at about half of the simulated search-stage cost. Because accuracy depends strongly on training hyperparameters, we also propose an evaluation protocol that compares DD methods under shared, randomly drawn training configurations and reports consistency alongside accuracy. We hope that the release of \textit{DataDistillBed}\footnote{Code and distilled datasets: \url{https://namelessness5.github.io/datadistillbed/}} will catalyze more rigorous, reproducible, and practically effective DD methods.
\end{abstract}

\section{Introduction}
\label{sec:intro}

\begin{figure*}[t]
    \centering
    \includegraphics[width=\linewidth]{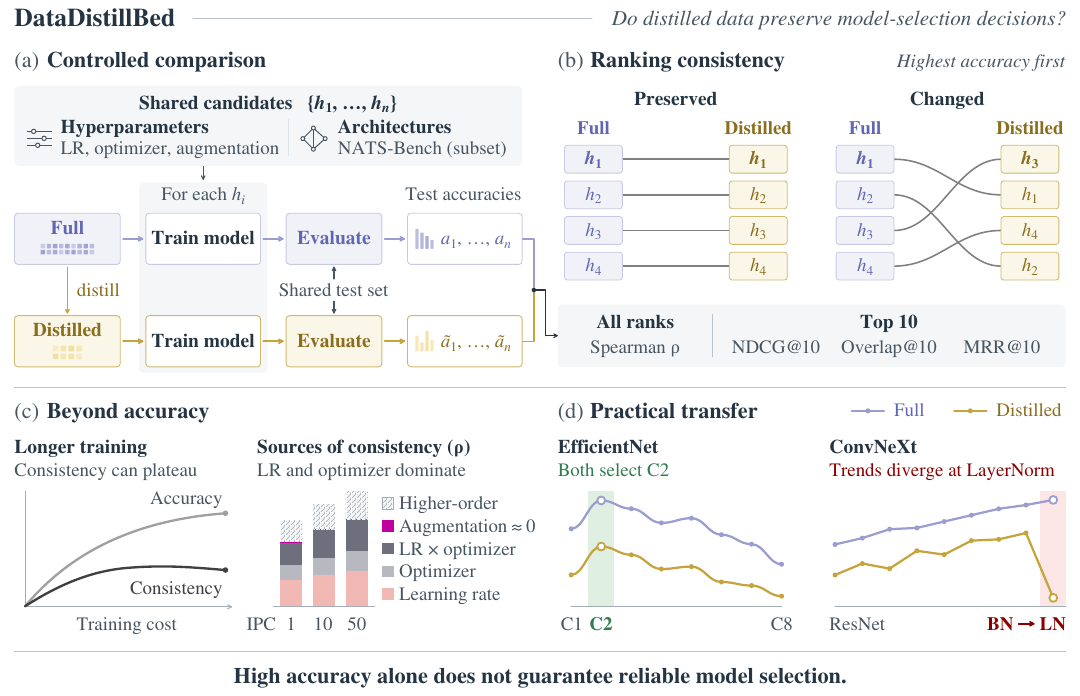}
    \caption{\textbf{Overview of DataDistillBed}. (a)~The same candidate configurations (training hyperparameters, NATS-Bench architectures) are trained on full and distilled data and tested on the same real test set. (b)~Consistency is the agreement of the two accuracy rankings, globally (Spearman's $\rho$) and at the top (NDCG, Overlap, MRR at $k=10$). (c)~Accuracy and consistency can diverge: longer training raises accuracy while consistency saturates, and the learning rate, optimizer and their interaction account for most of the global rank agreement (Figures~\ref{fig:acc_consistency_imgs_cifar} and~\ref{fig:decomposition}). (d)~Distilled data recover the best EfficientNet scaling but fail at the layer-normalization step of the ConvNeXt roadmap (Figure~\ref{fig:case_studies}). Mini-plots are schematic.}
    \label{fig:overview}
    \vspace{-8pt}
\end{figure*}

Dataset Distillation (DD)~\citep{datasetdistillation}, also known as Dataset Condensation, synthesizes a compact training set, often only a few images per class, from which a model should learn nearly as well as from the full dataset. Its main appeal is efficiency: if a small synthetic set can stand in for the full data, every training run becomes cheap, and workloads that train many models, such as hyperparameter optimization (HPO) and neural architecture search (NAS), become affordable even for increasingly large models~\citep{DC,DSA,DM,HCDC}. The field has advanced rapidly, with methods that scale to ImageNet-1K~\citep{SRe2L,RDED} and some that claim lossless distillation~\citep{DATM}.

Despite this progress, a critical question remains: \emph{does dataset distillation truly deliver on its promises?} We argue that the standard evaluation protocol does not. Most DD methods are assessed by the test accuracy of a model trained on the distilled dataset using a method-specific training recipe~\citep{dd-ranking}. These recipes are often incompletely specified and, in some cases, require training procedures whose cost rivals or even exceeds that of training on the full dataset. Consequently, the resulting accuracy alone reveals little about whether distilled data actually reduce training cost or provide a useful proxy for model selection.
In HPO and NAS, distilled data serve as inexpensive proxies for the full dataset: many candidate configurations are trained and evaluated on the distilled data, after which only the most promising candidates are trained on the full dataset. The proxy therefore need not reproduce the absolute performance attainable on the full data; rather, it must preserve the relative ranking of the candidate configurations. We refer to this property as \emph{consistency}, and argue that it is also a fundamental criterion for evaluating dataset distillation.

Consistency, however, has rarely been measured: evidence on it is limited to architectures and mixed~\citep{DC,DSA,DM,dc-bench,HCDC}, and to our knowledge, no study has systematically examined whether distilled data preserve the ranking of training hyperparameters, the main object of HPO. We therefore introduce \textbf{DataDistillBed} (Dataset Distillation Testbed), which evaluates DD beyond accuracy (Figure~\ref{fig:overview}). Following DomainBed~\citep{domainbed}, it tests all methods under one randomized protocol: candidate configurations are sampled from a search space and trained from scratch on both the full and the distilled training sets, and the two resulting rankings are compared, globally with Spearman's correlation and at the top with three top-$k$ metrics. We use two search spaces drawn from practice, training hyperparameters built on Bag of Tricks~\citep{bagoftricks} and architectures from NATS-Bench~\citep{nats-bench}. Because the testbed needs only the distilled data, any DD method can be evaluated in the same way. Its first release covers 13 methods and five datasets from CIFAR-10 to ImageNet-1K, and our experiments train more than 270,000 networks in total.

Our study shows that DD delivers on its promises only in part. At matched training budgets, the full dataset wins unless the budget is small, so distilled data do not yet replace it for training a model; their accuracy also depends strongly on the training recipe. As proxies for search, however, they rank training hyperparameters largely as the full dataset does in the evaluated CNN pipelines, though architectures less faithfully. Accuracy and consistency are related but not interchangeable; on CIFAR-10, for example, TESLA~\citep{TESLA} yields higher accuracy than DSA but ranks configurations less faithfully. Consistency must therefore be measured directly.

Our contributions are as follows:
\begin{itemize}[leftmargin=1.2em,nosep]
    \item We formalize consistency as an evaluation criterion for DD that complements accuracy, and build DataDistillBed to measure it at scale under a shared, randomized protocol (Section~\ref{sec:testbed}).
    \item We evaluate DD on both fronts: its accuracy under varying training recipes and at matched training budgets, and its consistency for training hyperparameters, architectures and two case studies that retrace the design of ConvNeXt~\citep{convnext} and EfficientNet~\citep{efficientnet}. We also analyze how consistency relates to accuracy (Sections~\ref{sec:experiments} and~\ref{sec:rethinking}).
    \item We turn the measurements into actionable guidance: which hyperparameters can be searched on distilled data, a search strategy that uses distilled data as a cheap first stage and matches the strongest full-data baselines at about half of the simulated search-stage compute, and a protocol for reporting the accuracy of DD methods (Section~\ref{sec:insights}).
\end{itemize}

\section{Related Work}
\textbf{Dataset Distillation.} Dataset Distillation was introduced by \citet{datasetdistillation} to replace a large training set with a compact synthetic one, and this bilevel meta-learning formulation was later made tractable with kernel ridge regression~\citep{KIP}. Subsequent methods can be grouped into gradient matching~\citep{DC,DSA,IDC,DREAM}, trajectory matching~\citep{MTT,DATM,FTD,ATT}, and distribution or feature matching~\citep{DM,CAFE,WMDD,M3D,NCFM,CVDD}. Recent work has also emphasized scaling and efficiency, including ImageNet-scale distillation~\citep{SRe2L}, constant-memory optimization~\citep{TESLA}, frequency-domain compression~\citep{FreD}, multi-backbone transfer~\citep{GVBSM}, self-supervised compression~\citep{SCDD}, and other efficient or robust variants~\citep{EDC,RDED,LD3M,LPLD,GUARD,HaBa}. Methods from 2025 and 2026 revisit how distilled data are represented, matched and synthesized~\citep{DDiF2025,CCFS2025,VLCPDD2025,OptimalQuantDD2026,LGD2026,InfMatch2026}.

\textbf{Benchmarks and Evaluation of Dataset Distillation.}
Existing evaluations of DD mostly judge distilled data by the quality of a model trained on them. Benchmarks compare methods under standardized protocols~\citep{dc-bench,dd-ranking,RD3} and, together with further analyses~\citep{LabelWorth,HardTruths,WhatDDLearn}, show that the reported accuracy depends heavily on how the model is trained, in particular on augmentation and soft labels; other benchmarks measure adversarial robustness, privacy and fairness~\citep{DD-RobustBench,beard-benchmark,TT-DD}. We ask a different question: whether distilled data rank candidate configurations as the full dataset does, which is what hyperparameter optimization and architecture search need. Evidence on this question is limited to architectures and mixed. Method papers report high correlations in a space of 720 ConvNets~\citep{DC,DSA,DM}, whereas DC-Bench~\citep{dc-bench} finds negative correlations for five methods and 100 NAS-Bench-201 architectures on CIFAR-10. DD-Ranking~\citep{dd-ranking} ranks distillation methods using accuracy measures that account for supervision and augmentation. HCDC~\citep{HCDC} designs a new condensation method to preserve rankings and tests it only on architecture spaces. With DataDistillBed, we conduct, to our knowledge, the first large-scale study of whether existing DD methods preserve the ranking of training hyperparameters. It spans 13 methods, five datasets up to ImageNet-1K and also an architecture search space, and it measures consistency both globally and at the top of the ranking. We also turn the measurements into practical guidance for using distilled data in hyperparameter search and for reporting the accuracy of DD methods.

\section{Dataset Distillation Testbed}
\label{sec:testbed}
\label{sec:settings}
DataDistillBed tests whether distilled data rank candidate training configurations, such as hyperparameter settings or network architectures, in the same order as the full dataset. It adapts the code and experimental protocol of DomainBed~\citep{domainbed}, a testbed for domain generalization, to dataset distillation. Its first release comprises 13 DD methods, five datasets, two search spaces (Section~\ref{sec:search_spaces}) and four consistency metrics (Section~\ref{sec:consistency}).

\subsection{Implementation of the Testbed}

\paragraph{Datasets.} DataDistillBed includes CIFAR-10 and CIFAR-100~\citep{cifar} at 32$\times$32 pixels, Tiny-ImageNet~\citep{tinyimagenet} at 64$\times$64, and two datasets of higher resolution, ImageNette~\citep{imagenette} (ten ImageNet classes) at 128$\times$128 and ImageNet-1K~\citep{imagenet} at 224$\times$224. A distilled dataset has 1, 10 or 50 images per class (IPC), and every run is tested on the same real test set.

\paragraph{DD methods.} The 13 methods form two families, which are evaluated on different networks. The eight \emph{ConvNet-based} methods synthesize images by matching what real data produce in a ConvNet: gradients for DC~\citep{DC} and DSA~\citep{DSA}, feature distributions for DM~\citep{DM} and NCFM~\citep{NCFM}, and training trajectories for MTT~\citep{MTT}, TESLA~\citep{TESLA}, ATT~\citep{ATT} and FreD~\citep{FreD}. They are evaluated on the ConvNet that is standard in DD, with three to five blocks depending on the resolution. The five \emph{ResNet-based} methods, SRe$^2$L~\citep{SRe2L}, SC-DD~\citep{SCDD}, CV-DD~\citep{CVDD}, G-VBSM~\citep{GVBSM} and WMDD~\citep{WMDD}, synthesize images from networks pretrained on the full data. A ResNet-18 learns from their images by knowledge distillation (KD)~\citep{knowledgedistillation}, with soft labels for every augmented batch from a ResNet-18 teacher pretrained on the full training set. Because the ConvNet-based methods have no such teacher, we also evaluate the five sets a second time with hard labels and no teacher, exactly as the ConvNet-based sets are evaluated, and compare the two evaluations in Section~\ref{sec:rethinking}. We use the distilled datasets released by the authors or regenerate them with the official code, and evaluate a method on a dataset only if one of the two is available (Appendix~\ref{app:reproducibility}).

\paragraph{Paired runs.} For each dataset and family, we draw configurations from a search space (Section~\ref{sec:search_spaces}) and train each one from scratch on the full training set and on every distilled set of the family. Unless noted otherwise, the two runs of a configuration share its hyperparameters and random seed but not the number of epochs: full-data runs train for 100 epochs (50 on ImageNette, 300 on ImageNet-1K), and distilled runs for 50 to 1000. The teacher of a ResNet-based method is used only on its distilled data; on the full data, the network learns from the hard labels. Each side then ranks the configurations by their final test accuracy.

\paragraph{Trial seeds.} As in DomainBed, configurations are sampled at random~\citep{randomsearch}, and each experiment is repeated with three trial seeds, which redraw every random choice, from the configurations to the seeds of the runs. Unless noted otherwise, a trial seed has 100 configurations (20 on ImageNet-1K); consistency is measured within each trial seed and averaged over the three. In total, our experiments train more than 270,000 networks.

\subsection{Consistency in Dataset Distillation}
\label{sec:consistency}
Hyperparameter optimization and neural architecture search are among the most promising applications of dataset distillation: they train many candidate models, and distilled data make each one cheap to train~\citep{dc-bench,HCDC}. The candidates are compared on the distilled data, and only the best is then trained on the full dataset, so the search needs the distilled data to rank the candidates as the full dataset does, not to reach its accuracy. We call this agreement \emph{consistency}. The usual evaluation of DD, with a single fixed training recipe, cannot measure it.

\paragraph{Definition.} Apart from the training data and the network parameters, every setting of a training run is a hyperparameter, from the optimizer to the augmentation and even the architecture. Let $\mathrm{Acc}(h, D)$ be the test accuracy of a network trained with configuration $h$ of a search space $H$ on a training set $D$. An ideal distilled dataset $D_{\mathrm{syn}}$ orders all configurations as the full training set $D_{\mathrm{full}}$ does,
\begin{equation}
\operatorname*{argsort}_{h \in H}\, \mathrm{Acc}(h, D_{\mathrm{full}}) = \operatorname*{argsort}_{h \in H}\, \mathrm{Acc}(h, D_{\mathrm{syn}}),
\label{eq:ideaDD}
\end{equation}
so that the best configuration on the distilled data is also the best on the full data. As $H$ is too large to evaluate, we sample a subset $H_s \subset H$ at random and define consistency as the similarity of the two rankings on it:
\begin{equation}
\operatorname{Sim}\bigl(\{\mathrm{Acc}(h, D_{\mathrm{full}})\}_{h \in H_s},\ \{\mathrm{Acc}(h, D_{\mathrm{syn}})\}_{h \in H_s}\bigr).
\label{eq:actualmetrix}
\end{equation}

\paragraph{Metrics.}
\label{sec: evaluation_metrics}
We measure this similarity with four metrics (Appendix~\ref{app:evaluation_metrics}). Spearman's rank correlation~$\rho$ measures the agreement of the whole rankings. A search, however, keeps only the best candidates, so three metrics focus on the top of the ranking, with $k=10$: NDCG@$k$ (quality of the ordered top list), Overlap@$k$ (recovery of the true top $k$) and MRR@$k$ (how early the distilled picks appear in the full-data ranking).

\subsection{Search Spaces}
\label{sec:search_spaces}

\paragraph{Hyperparameter search space.} Our space of training hyperparameters builds on Bag of Tricks~\citep{bagoftricks}, whose refinements of the training procedure improved ResNet-50~\citep{resnet} on ImageNet and reflect common practice, so that the sampled configurations resemble the candidates of a real search. Its 12 dimensions are batch size, learning rate, optimizer, weight decay, warm-up, learning-rate schedule, no-bias decay, distillation temperature, augmentation, label smoothing, mixup or CutMix, and mixed precision (Appendix~\ref{app:tricks_search_space}).

\paragraph{Architecture search space.} We use the topology search space of NATS-Bench~\citep{nats-bench}, a standard NAS benchmark of 15,625 cell-based architectures, on CIFAR-10 and CIFAR-100. Each configuration pairs an architecture with two training switches drawn at random, DSA augmentation~\citep{DSA} and mixup~\citep{mixup}; the other hyperparameters are fixed (Section~\ref{sec:nas}).

\section{Experiments}
\label{sec:experiments}
We first examine what the accuracy reported by DD methods measures (Section~\ref{sec:accuracy}), and then test whether distilled data deliver on their promise as a proxy for search (Section~\ref{sec:promise}).

\subsection{What Does Reported Accuracy Mean?}
\label{sec:accuracy}
Recent DD methods report ever higher accuracy on the standard benchmarks, and some come close to the accuracy of training on the full dataset. Two observations qualify these numbers.

\begin{figure*}[t]
  \centering
  \includegraphics[width=\linewidth]{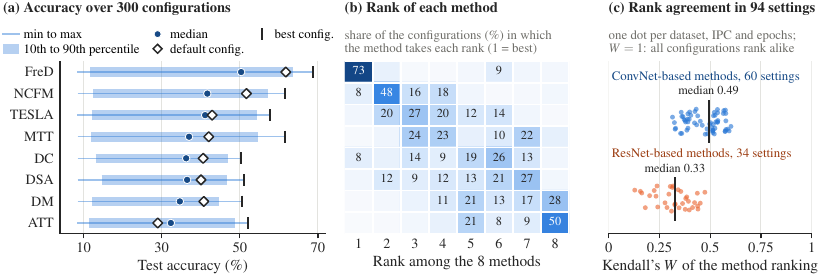}
  \caption{\textbf{The accuracy of distilled data, and the ranking of DD methods, depend on the training hyperparameters.} (a)~Accuracy of each method under the same 300 sampled configurations (CIFAR-10, ConvNet, IPC 10, 300 epochs). (b)~How often each method takes each rank when all eight are trained under the same configuration. (c)~Kendall's $W$ of the method rankings across configurations, in each of 94 settings.}
  \label{fig:hp_sensitivity}
\end{figure*}

\subsubsection{Sensitivity to training hyperparameters}
\label{sec:hp_sensitivity}

The accuracy of a distilled dataset is measured by training a network on it, with hyperparameters that each DD method chooses on its own. These choices differ from paper to paper~\citep{dd-ranking}, follow no established convention and are often under-specified: only 4 of the 13 papers state the number of training epochs, which the other nine set in their code, at 40 to 2{,}000 (Table~\ref{tab:official_budgets}).

Figure~\ref{fig:hp_sensitivity} shows how much these choices matter. We train the CIFAR-10 sets (IPC 10) of all eight ConvNet-based methods under the same 300 sampled configurations. For every method, accuracy varies by 32 to 52 points between the 10th and the 90th percentile configuration, whereas the medians of the eight methods lie within 18 points of each other (Figure~\ref{fig:hp_sensitivity}a). The ranking of the methods changes with the configuration as well (Figure~\ref{fig:hp_sensitivity}b): across 94 combinations of dataset, IPC and training length, Kendall's $W$~\citep{kendall1939problem} of the method rankings has a median of only 0.49 for the ConvNet-based and 0.33 for the ResNet-based methods, where a configuration-independent ranking would give 1 (Figure~\ref{fig:hp_sensitivity}c). Training on the full dataset is similarly sensitive, so the lesson is not that distilled data are fragile, but that an accuracy, and any leaderboard built from such numbers, is meaningful only together with the training configuration and the tuning effort behind it (Section~\ref{sec:reporting}).

\subsubsection{Accuracy at matched training budgets}
\label{sec:budget_matched}

\begin{figure*}[t]
  \centering
  \includegraphics[width=\linewidth]{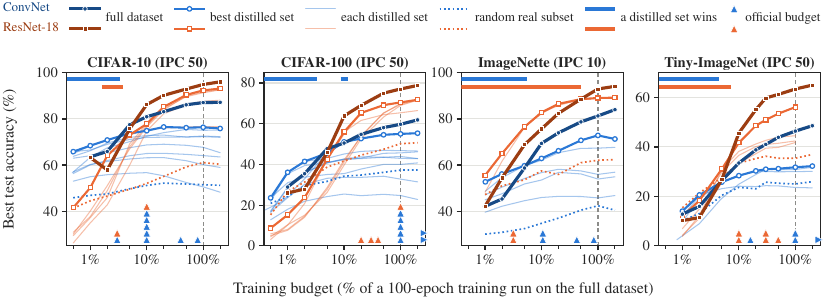}
  \caption{\textbf{Distilled data versus the full dataset at matched training budgets.} A budget of $b\%$ is $b\%$ of a 100-epoch run on the full dataset, that is, $b \times N$ processed training images ($N$: number of training images in the full dataset). Each point is the best final test accuracy over 10 fixed configurations, each trained from scratch at that budget. Bars along the top: budgets at which a distilled set wins. Dashed line: one full training run. Triangles: the official evaluation budget of each method at this IPC (arrows: beyond 200\%; Table~\ref{tab:official_budgets}). ResNet-based distilled sets train with a teacher, which the axis does not count. Details: Appendix~\ref{app:budget_matched}.}
  \label{fig:acc_imgs}
\end{figure*}

DD promises a model of comparable accuracy for a fraction of the training cost, so the fair comparison with the full dataset is at the same training budget, counted in processed training images (Figure~\ref{fig:acc_imgs}).

Distilled sets lead only at small budgets: on CIFAR-10, the last lead ends at about 3.8\% of a full training run, and on CIFAR-100 with ResNet-18, no method leads at any budget. Even on the small ImageNette, the full dataset overtakes every distilled set before one full run, and beyond the crossover the gap keeps growing (Appendix~\ref{app:budget_matched}). Yet the methods' own evaluation protocols mostly train past the crossover: 32 of their 36 official budgets (triangles) lie beyond it, and 11 amount to at least one full run (Table~\ref{tab:official_budgets}).

Together, these observations give our first conclusion: distilled data cannot yet replace the full dataset for training an equally accurate model, and a reported accuracy is hard to interpret without its training configuration. A proxy for search, however, need not reach full accuracy; it only needs to rank candidate configurations as the full dataset does. One might expect the most accurate distilled dataset to be the best proxy as well, so that accuracy leaderboards would settle the question. They do not, as Section~\ref{sec:rethinking} shows.

\subsection{Does Dataset Distillation Deliver on Its Promise?}
\label{sec:promise}
We test this promise, a consistent proxy for hyperparameter and architecture search, in the HPO and NAS search spaces and in two practical case studies.

\begin{table*}[t]
\centering
\caption{\textbf{HPO consistency of all 13 DD methods at IPC 50.} Spearman's $\rho$ over all configurations; NDCG, Overlap (Ovl.) and MRR over the ten best. Higher is better; at chance, NDCG is 0.47 to 0.73, Ovl.\ 0.10 and MRR 0.05 (MRR cannot exceed 0.29). ConvNet and ResNet-18 define separate HPO tasks, each using the same architecture for the proxy and full-data runs. Means over three trial seeds of about 100 configurations (ResNet-18 on Tiny-ImageNet: one seed; std of $\rho$ at most 0.09). Distilled data are trained for 350 epochs on CIFAR and 200 (ConvNet) or 300 (ResNet-18) on Tiny-ImageNet. Bold: best of each family.}
\label{tab:tricks_main}
\small
\setlength{\tabcolsep}{0pt}
\renewcommand{\arraystretch}{1.1}
\begin{tabular*}{\textwidth}{@{\extracolsep{\fill}} l *{4}{c} @{\hspace{5pt}} *{4}{c} @{\hspace{5pt}} *{4}{c} @{}}
\toprule
 & \multicolumn{4}{c}{CIFAR-10} & \multicolumn{4}{c}{CIFAR-100} & \multicolumn{4}{c}{Tiny-ImageNet} \\
\cmidrule(lr){2-5} \cmidrule(lr){6-9} \cmidrule(l){10-13}
Method & $\rho$ & NDCG & Ovl. & MRR & $\rho$ & NDCG & Ovl. & MRR & $\rho$ & NDCG & Ovl. & MRR \\
\midrule
\multicolumn{13}{@{}l}{\textit{ConvNet-based methods} (ConvNet, trained without a teacher)} \\
ATT                    & 0.833 & 0.988 & 0.70 & 0.240 & 0.852 & 0.915 & 0.43 & 0.173 & 0.843 & 0.872 & 0.43 & 0.121 \\
DC                     & 0.824 & 0.978 & 0.53 & 0.187 & 0.853 & 0.929 & 0.37 & 0.110 & -- & -- & -- & -- \\
DM                     & 0.833 & 0.987 & 0.63 & 0.211 & \textbf{0.952} & \textbf{0.984} & 0.67 & 0.261 & -- & -- & -- & -- \\
DSA                    & 0.838 & 0.986 & 0.57 & 0.196 & 0.949 & \textbf{0.984} & 0.67 & \textbf{0.269} & -- & -- & -- & -- \\
FreD                   & 0.872 & 0.984 & 0.63 & 0.243 & 0.883 & 0.942 & 0.47 & 0.209 & -- & -- & -- & -- \\
MTT                    & 0.820 & 0.982 & 0.60 & 0.226 & 0.883 & 0.944 & 0.47 & 0.210 & 0.924 & 0.933 & 0.63 & 0.227 \\
NCFM                   & \textbf{0.914} & \textbf{0.992} & \textbf{0.73} & \textbf{0.272} & 0.932 & \textbf{0.984} & \textbf{0.70} & 0.262 & 0.871 & 0.900 & 0.40 & 0.115 \\
TESLA                  & 0.816 & 0.986 & 0.60 & 0.231 & 0.837 & 0.887 & 0.27 & 0.170 & \textbf{0.926} & \textbf{0.948} & \textbf{0.67} & \textbf{0.232} \\
\midrule
\multicolumn{13}{@{}l}{\textit{ResNet-based methods} (ResNet-18, trained with knowledge distillation from a teacher)} \\
CV-DD                  & 0.654 & \textbf{0.959} & 0.27 & 0.079 & 0.813 & 0.899 & 0.33 & 0.139 & 0.864 & 0.971 & 0.60 & 0.264 \\
G-VBSM                 & 0.633 & 0.945 & 0.27 & 0.077 & 0.847 & 0.946 & 0.37 & 0.167 & 0.865 & 0.955 & 0.70 & 0.265 \\
SC-DD                  & \textbf{0.726} & 0.954 & \textbf{0.37} & \textbf{0.107} & \textbf{0.865} & 0.965 & 0.50 & 0.198 & -- & -- & -- & -- \\
SRe$^2$L               & 0.697 & 0.956 & 0.27 & 0.083 & 0.862 & 0.963 & 0.50 & 0.193 & 0.872 & \textbf{0.984} & \textbf{0.80} & \textbf{0.282} \\
WMDD                   & 0.715 & 0.953 & 0.33 & 0.088 & 0.859 & \textbf{0.966} & \textbf{0.53} & \textbf{0.200} & \textbf{0.890} & 0.917 & 0.60 & 0.255 \\
\bottomrule
\end{tabular*}
\end{table*}

\subsubsection{HPO evaluation}
\label{sec:tricks}
\begin{figure*}[t]
    \centering
    \includegraphics[width=\linewidth]{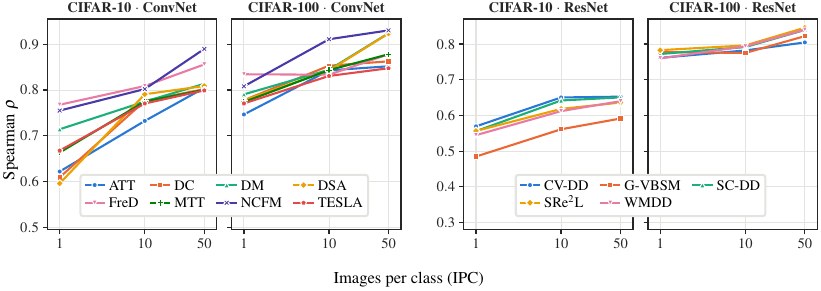}
    \caption{\textbf{Trend of HPO consistency across IPCs.} Spearman's $\rho$ in the four dataset and family settings, averaged over the training lengths shared by the methods of each panel (std per point at most 0.09). For FreD and NCFM, IPC is the equivalent storage budget.}
    \label{fig:consistency_trend}
\end{figure*}

\begin{table}[t]
\begin{minipage}[b]{0.45\textwidth}
\caption{\textbf{HPO consistency on ImageNette and ImageNet-1K.} $\rho_{\mathrm{v}}$ uses pairs with final full-data accuracy $\geq 2/C$, where $C$ is the class count. \mbox{ImageNet-1K}: 300 epochs with mixed precision, 58 distinct configurations of three seeds ranked together. Bold: best per block.}
\label{tab:tricks_highres}
\small
\setlength{\tabcolsep}{0pt}
\renewcommand{\arraystretch}{1.05}
\begin{tabular*}{\linewidth}[b]{@{\extracolsep{\fill}} l *{5}{c} @{}}
\toprule
 & \multicolumn{2}{c}{Spearman} & \multicolumn{3}{c}{Top 10} \\
\cmidrule(lr){2-3} \cmidrule(l){4-6}
Method & $\rho$ & $\rho_{\mathrm{v}}$ & NDCG & Ovl. & MRR \\
\midrule
\multicolumn{6}{@{}l}{\rlap{\textit{ImageNette}, ConvNet, IPC 1, 1000 epochs}} \\
ATT        & 0.546 & 0.335 & 0.802 & 0.20 & 0.069 \\
MTT        & 0.583 & 0.401 & 0.835 & 0.17 & 0.095 \\
NCFM       & \textbf{0.750} & \textbf{0.611} & \textbf{0.878} & \textbf{0.27} & \textbf{0.126} \\
TESLA      & 0.576 & 0.391 & 0.852 & 0.20 & 0.076 \\
\multicolumn{6}{@{}l}{\rlap{\textit{ImageNette}, ConvNet, IPC 10, 500 epochs}} \\
ATT        & 0.669 & 0.535 & 0.842 & 0.20 & 0.072 \\
MTT        & 0.806 & 0.716 & 0.899 & 0.37 & 0.172 \\
NCFM       & \textbf{0.856} & \textbf{0.785} & \textbf{0.930} & \textbf{0.43} & \textbf{0.189} \\
TESLA      & 0.788 & 0.693 & 0.899 & 0.40 & 0.141 \\
\cmidrule(r){1-6}
\textit{Chance} & 0 & 0 & 0.614 & 0.10 & 0.052 \\
\midrule
\multicolumn{6}{@{}l}{\rlap{\textit{ImageNet-1K}, ResNet-18 + KD, IPC 50}} \\
CV-DD      & \textbf{0.636} & \textbf{0.782} & \textbf{0.766} & \textbf{0.70} & \textbf{0.254} \\
G-VBSM     & 0.612 & 0.765 & 0.703 & 0.60 & 0.236 \\
SRe$^2$L   & 0.606 & 0.778 & 0.737 & 0.60 & 0.237 \\
WMDD       & 0.613 & 0.781 & \textbf{0.766} & \textbf{0.70} & \textbf{0.254} \\
\cmidrule(r){1-6}
\textit{Chance} & 0 & 0 & 0.510 & 0.17 & 0.080 \\
\bottomrule
\end{tabular*}
\end{minipage}\hfill
\begin{minipage}[b]{0.5\textwidth}
\caption{\textbf{NAS consistency on NATS-Bench.} For 100 architectures per seed, Spearman's $\rho$ between their rankings on distilled and on full data (30 epochs), within each augmentation setting, averaged over the settings and three seeds (maximum std about 0.15; Appendix~\ref{app:nats}). Bold: best per block.}
\label{tab:nas}
\small
\setlength{\tabcolsep}{0pt}
\renewcommand{\arraystretch}{1.05}
\begin{tabular*}{\linewidth}[b]{@{\extracolsep{\fill}} l *{3}{>{\raggedleft\arraybackslash}p{2.6em}} @{\hspace{6pt}} *{3}{>{\raggedleft\arraybackslash}p{2.6em}} @{}}
\toprule
 & \multicolumn{3}{c}{CIFAR-10, IPC} & \multicolumn{3}{c}{CIFAR-100, IPC} \\
\cmidrule(lr){2-4} \cmidrule(l){5-7}
Method & 1 & 10 & 50 & 1 & 10 & 50 \\
\midrule
\multicolumn{7}{@{}l}{\textit{ConvNet-based methods}} \\
ATT      & 0.22 & $-$0.06 & \textbf{0.55} & 0.21 & 0.59 & \textbf{0.63} \\
DC       & 0.09 & 0.21 & 0.23 & 0.17 & 0.18 & 0.06 \\
DM       & $-$0.27 & 0.12 & 0.40 & $-$0.10 & 0.27 & 0.60 \\
DSA      & 0.18 & 0.28 & 0.38 & 0.26 & \textbf{0.65} & 0.52 \\
FreD     & \textbf{0.34} & \textbf{0.66} & 0.54 & \textbf{0.65} & \mbox{0.50} & \mbox{0.41} \\
MTT      & $-$0.09 & 0.31 & 0.51 & 0.30 & 0.51 & 0.44 \\
NCFM     & 0.10 & 0.27 & 0.40 & 0.25 & 0.36 & 0.24 \\
TESLA    & 0.01 & 0.31 & 0.52 & 0.36 & 0.41 & 0.23 \\
\cmidrule(r){1-7}
\textit{Median} & 0.09 & 0.27 & 0.45 & 0.26 & \mbox{0.46} & \mbox{0.43} \\
\midrule
\multicolumn{7}{@{}l}{\textit{ResNet-based methods}} \\
CV-DD    & 0.01 & 0.17 & 0.30 & 0.23 & 0.38 & 0.75 \\
G-VBSM   & $-$0.21 & 0.02 & 0.32 & 0.15 & 0.41 & \textbf{0.95} \\
SC-DD    & \textbf{0.16} & \textbf{0.31} & \textbf{0.55} & 0.16 & 0.44 & 0.75 \\
SRe$^2$L & 0.06 & 0.29 & 0.54 & \textbf{0.30} & \textbf{0.47} & 0.75 \\
WMDD     & $-$0.20 & 0.26 & 0.52 & 0.27 & \textbf{0.47} & 0.78 \\
\cmidrule(r){1-7}
\textit{Median} & 0.01 & 0.26 & 0.52 & 0.23 & 0.44 & 0.75 \\
\bottomrule
\end{tabular*}
\end{minipage}
\end{table}

Table~\ref{tab:tricks_main} reports all four metrics at IPC 50. The distilled sets preserve the global order of the configurations well ($\rho$ from 0.63 to 0.95) but recover the best configurations less reliably: on CIFAR-10, the ResNet-based methods find fewer than four of the ten best (Overlap 0.27 to 0.37, against 0.10 at chance), with their teacher and without it (Appendix~\ref{app:hard_labels}). No method is the most consistent everywhere; among the ConvNet-based methods, NCFM leads on CIFAR-10, DM and DSA on CIFAR-100, and TESLA and MTT on Tiny-ImageNet. Consistency generally rises with IPC (Figure~\ref{fig:consistency_trend}): the median $\rho$ over the 26 method and dataset pairs grows from 0.76 at IPC 1 to 0.79 at IPC 10 and 0.83 at IPC 50.

Averaged over training lengths, FreD leads the ConvNet-based methods at IPC 1 on both CIFAR datasets and at IPC 10 on CIFAR-10. NCFM leads at IPC 10 on CIFAR-100 and at IPC 50 on both datasets. Table~\ref{tab:cross_arch_hpo} examines HPO rankings across evaluation architectures and supervision settings.

\paragraph{Higher-resolution datasets.} Table~\ref{tab:tricks_highres} extends the evaluation to ImageNette and ImageNet-1K. On these datasets, about a fifth of the configurations end below twice the chance accuracy on the full data, and a distilled set that merely separates them from the rest already earns a high $\rho$. We therefore also report $\rho_{\mathrm{v}}$, the correlation over the remaining configurations (Table~\ref{tab:population_sensitivity} examines the sensitivity to this population). On ImageNette, this distinction matters: $\rho$ is 0.55 to 0.86, but $\rho_{\mathrm{v}}$ only 0.33 to 0.61 at IPC 1 and 0.54 to 0.79 at IPC 10, whereas the two differ by at most 0.08 on CIFAR and Tiny-ImageNet. On ImageNet-1K, where we pool the configurations of the three seeds to obtain enough for a top 10, the four distilled sets reach a $\rho_{\mathrm{v}}$ of 0.77 to 0.78, and six or seven of the ten configurations that each selects are among the ten best.

\subsubsection{NAS evaluation}
\label{sec:nas}
We now turn from training hyperparameters to architectures, the setting of earlier studies of DD for search~\citep{DC,DSA,DM,dc-bench,HCDC}. Each architecture configuration is trained on the distilled data and for 30 epochs on the full dataset. The two training switches help on distilled data but hurt the short full-data runs, so a ranking that mixes architectures and switches is dominated by the switches and correlates near zero for most methods (Appendix~\ref{app:nats}). We therefore correlate the rankings within each switch setting and average over the settings, which isolates the architecture ranking.

Table~\ref{tab:nas} shows that architecture rankings are preserved less well than hyperparameter rankings: the median correlation over the 26 method and dataset pairs rises from 0.17 at IPC 1 to 0.52 at IPC 50, against 0.76 to 0.83 in the hyperparameter space, and several methods stay near or below zero at IPC 1. On CIFAR-100 at IPC 50, the ResNet-based methods reach 0.75 to 0.95, possibly because knowledge distillation provides a more stable training signal; on CIFAR-10 the two families perform comparably.

\subsubsection{Case studies}
\label{sec:case_studies}

Sampled search spaces test many design decisions at once. We finally ask whether distilled data can guide two published design processes on ImageNet-1K: the ConvNeXt design roadmap~\citep{convnext}, which modernizes a ResNet-50 into ConvNeXt-T one design change at a time, and the compound scaling of EfficientNet-B0~\citep{efficientnet} over depth and width at its native resolution. Full-data models are trained with standard supervised learning, and models on the distilled sets of the five ResNet-based methods with knowledge distillation. Appendix~\ref{app:hard_labels} repeats both studies with hard labels in place of the teacher.

\begin{figure*}[t]
  \centering
  \includegraphics[width=\linewidth]{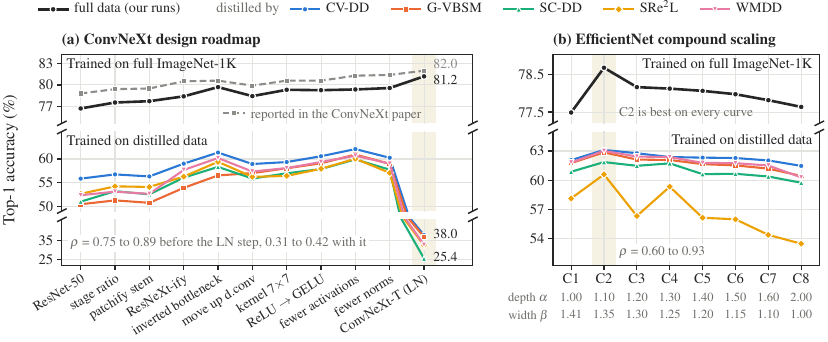}
  {\phantomsubcaption\label{fig:convnext_consistency}}
  {\phantomsubcaption\label{fig:EfficientNet_consistency_result}}
  \caption{\textbf{Practical case studies on ImageNet-1K.} (a)~Along the ConvNeXt design roadmap, distilled data track the full-data trend until the final step, where introducing LayerNorm (LN) helps on full data but makes every distilled set collapse. (b)~Across eight fixed-resolution EfficientNet scaling configurations, full and distilled data agree on the best one, C2. $\rho$: Spearman correlation with our full-data runs (range over the five DD methods).}
  \label{fig:case_studies}
\end{figure*}

Along the ConvNeXt roadmap (Figure~\ref{fig:convnext_consistency}), distilled data track the full-data trend until the final step, which replaces batch normalization with layer normalization: this step helps on the full data, but every distilled-data curve collapses, with the teacher and without it, so DD misses the overall improvement of the roadmap. For EfficientNet (Figure~\ref{fig:EfficientNet_consistency_result}; Table~\ref{tab:scaling_configs}), full and distilled data agree on the best of the eight depth and width configurations for all five methods, so distilled data trained with the teacher can guide depth and width scaling at the native resolution. Without the teacher, this agreement disappears: the order of the eight configurations is not recovered ($\rho$ between $-0.24$ and $0.31$), and only one of the five series selects C2 (Appendix~\ref{app:hard_labels}). These results suggest that distilled data trained with the teacher can guide structural search within the resolution and normalization regime used for distillation.

Across these evaluations, DD delivers on its promise only in part: distilled data rank training hyperparameters largely as the full dataset does, and more faithfully with more images per class, but architectures less faithfully.

\section{Rethinking the Pursuit of Accuracy in Dataset Distillation}
\label{sec:rethinking}
Is the most accurate distilled dataset also the best proxy for search? The question matters in practice: if accuracy and consistency diverge, pursuing accuracy alone can select a less faithful proxy, and with it worse hyperparameters. We compare the two in the hyperparameter search space, first across methods and then along the training budget.

\begin{figure*}[t]
  \centering
  \includegraphics[width=\linewidth]{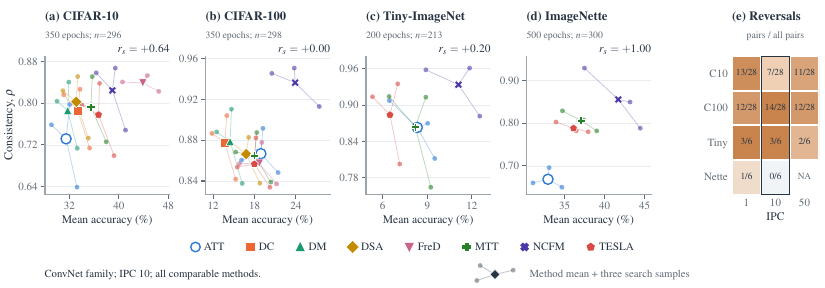}
  \caption{\textbf{Higher accuracy does not guarantee higher rank consistency.} (a) to (d): Mean test accuracy and consistency $\rho$ of the ConvNet-based methods at IPC 10. Small dots: three configuration samples, which all methods share (not independently distilled datasets); large markers: their means. $r_s$: rank correlation of the method means; $n$: configuration-trial pairs. (e)~Reversed method pairs out of all pairs, within each dataset and IPC; the outlined column corresponds to (a) to (d).}
  \label{fig:acc_consistency}
\end{figure*}

\paragraph{Across methods.} Figure~\ref{fig:acc_consistency} compares the ConvNet-based methods at IPC 10 on four datasets, with the training budget fixed within a panel. Accuracy and consistency are related but not interchangeable. On CIFAR-10, TESLA is more accurate than DSA on average but ranks the configurations less faithfully; on CIFAR-100, FreD is more accurate than DC (18.7\% versus 13.7\%) but less consistent ($\rho=0.857$ versus $0.878$), and both reversals hold in all three configuration samples. Such reversals of the method order appear in ten of the eleven available settings, including all three IPCs of Tiny-ImageNet (Figure~\ref{fig:acc_consistency}e); only on ImageNette at IPC 10 do the two orders agree. Choosing a distilled dataset by its accuracy can therefore select a less faithful proxy, so consistency has to be evaluated directly.

\paragraph{Across label protocols.} \leavevmode For each ResNet-based set, we use the same configurations and seeds for knowledge distillation and hard-label training (Appendix~\ref{app:hard_labels}). Earlier studies found that soft labels can substantially improve test accuracy~\citep{LabelWorth,HardTruths}. In our experiments, removing the teacher lowers the best accuracy by 15 to 46 points at IPC 50. Its effect on global rank consistency varies across settings, but the mean Spearman correlation with the full-data ranking changes little (mean change 0.00). Without the teacher, the ResNet-based sets also come close to the ConvNet-based sets on CIFAR-100 and Tiny-ImageNet but stay below them on CIFAR-10.

\begin{figure*}[t]
  \centering
  \includegraphics[width=\linewidth]{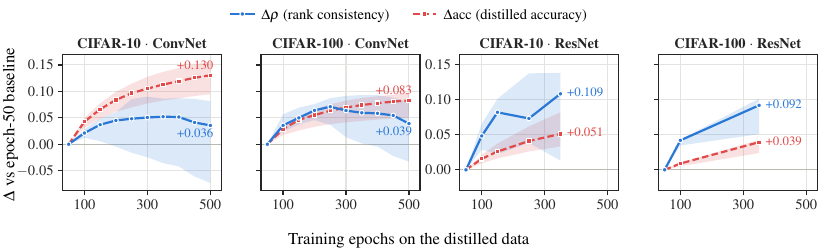}
  \caption{\textbf{Accuracy and consistency as training on the distilled data runs longer.} Change of distilled-data accuracy ($\Delta$acc) and consistency ($\Delta\rho$) relative to 50 epochs, median over methods and IPCs (bands: interquartile range).}
  \label{fig:acc_consistency_imgs_cifar}
\end{figure*}

\paragraph{Along the training budget.} On CIFAR-10 and CIFAR-100, longer training on the distilled data keeps raising accuracy, whereas consistency saturates by 200 to 300 epochs and then declines for the ConvNet-based methods; for the ResNet-based methods, it still rises, by about 0.1 between 50 and 350 epochs (Figure~\ref{fig:acc_consistency_imgs_cifar}). For the ConvNet-based methods, many training epochs are thus unnecessary when consistency is the goal, and the extra accuracy can even come at its expense. Rather than chasing accuracy over hundreds or thousands of epochs, DD methods that aim at efficient training should seek higher consistency with fewer training steps.

\section{Actionable Insights}
\label{sec:insights}

Sections~\ref{sec:experiments} and~\ref{sec:rethinking} already yield two rules for using distilled data in a search: more images per class give more faithful rankings, and longer training brings diminishing returns. The HPO runs on CIFAR-10, CIFAR-100 and Tiny-ImageNet (both pipelines, about 300 configurations per setting) support three further analyses: which hyperparameters distilled data can rank, how they can make a search cheaper, and how DD methods should report accuracy.

\begin{figure*}[t]
  \centering
  \includegraphics[width=\linewidth]{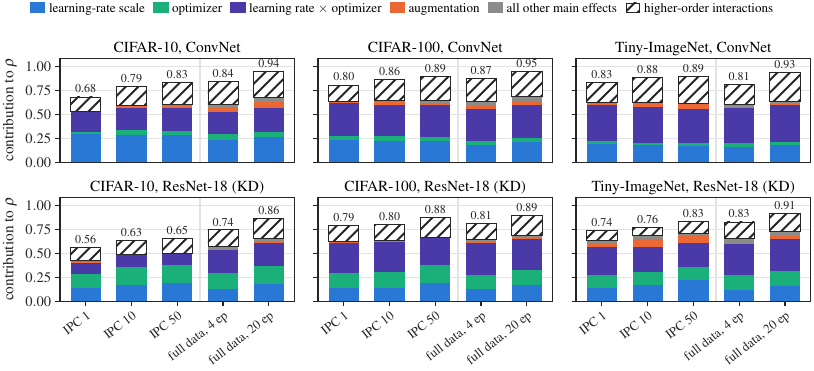}
  \caption{\textbf{Where the consistency comes from.} Consistency $\rho$ of cheap evaluations with the 100-epoch full-data ranking (number above each bar), split into the contributions of hyperparameter groups: distilled data at IPC 1, 10 and 50 (mean over methods and training lengths), next to full-data runs stopped after 4 and 20 epochs.}
  \label{fig:decomposition}
\end{figure*}

\subsection{Which Hyperparameters Can Be Searched on Distilled Data?}
\label{sec:which_hp}

Spearman's $\rho$ summarizes the agreement over whole configurations. To see which hyperparameters produce it, we decompose it: because the search space samples every hyperparameter independently, $\rho$ splits into one term per hyperparameter, one for the interaction of learning rate and optimizer, and a remainder of higher-order interactions (Figure~\ref{fig:decomposition}). We estimate each contribution from the covariance of its effects on the full-data and proxy ranks, using out-of-fold estimates and a permutation-null correction.

In the evaluated pipelines, the effective learning rate, optimizer and their interaction account for most of the global rank agreement (70\% of $\rho$ with the ConvNet pipeline and 76\% with ResNet-18). The proxy rejects poor optimizers but cannot tell AdamW from Adam and NAdam, and with ResNet-18 it over-values heavy augmentation; letting it choose the optimizer or the augmentation costs up to 8 and 2 points of full-data accuracy. These results support proxy screening followed by full-data confirmation.

\begin{figure*}[t]
  \centering
  \includegraphics[width=\linewidth]{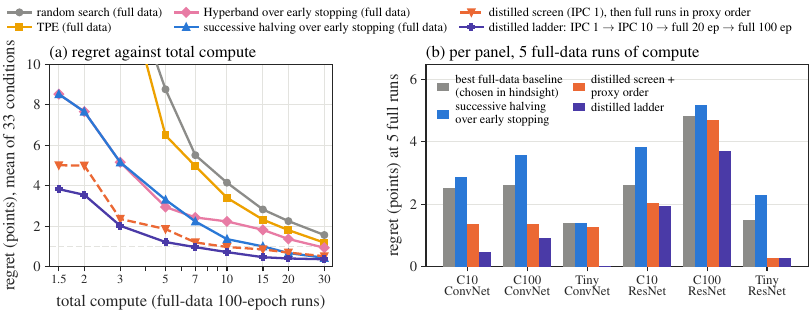}
  \caption{\textbf{Distilled data as the first stage of a hyperparameter search.} (a)~Regret of the recommended configuration (points of full-data accuracy below the best in the pool) against total compute, distilled evaluations included; mean over 33 conditions (dataset, pipeline, DD method). (b)~Regret at a compute of 5 full-data runs, per dataset and pipeline.}
  \label{fig:search}
\end{figure*}

\subsection{Distilled Data as the First Stage of a Cheaper Search}
\label{sec:search}

The findings so far suggest using distilled data not to replace a full-data search but to start it, discarding poor configurations cheaply before full-data runs settle the rest. Because every configuration was trained on the full dataset and on every distilled dataset, we can test this idea, like any other search strategy, by table lookup, as in tabular HPO benchmarks~\citep{hpobench,hpob}. A strategy spends a compute budget, counted in full-data 100-epoch runs including all distilled evaluations, and recommends one configuration, whose regret is its full-data accuracy gap to the best configuration in the pool. We compare full-data baselines (random search~\citep{randomsearch}, TPE~\citep{tpe}, and successive halving~\citep{successivehalving} and Hyperband~\citep{hyperband} over early stopping) with a \emph{ladder} built from our findings: all candidates train at IPC 1 for 50 epochs, about a thousandth of a full-data run each; the best are promoted to IPC 10 for 100 epochs, then to 20 full-data epochs and finally to 100. The rise of consistency with IPC orders the stages, the diminishing returns of longer training keep the distilled stages short, and the full-data stages re-rank the shortlisted configurations.

The simulated ladder beats the full-data baselines in mean regret at every tested budget (Figure~\ref{fig:search}): the best of them needs 1.9 to 2.5 times more compute to match its regret, and the ladder beats successive halving in at least 94\% of the 33 conditions. A live run on CIFAR-100 with MTT and WMDD, on five pools of 300 new configurations each, confirms the simulation (Appendix~\ref{app:live_ladder}). There, the distilled ladder and a matched ladder that screens with random real subsets both beat full-data random search and successive halving at both budgets, and the two differ by at most 0.27 points in mean held-out accuracy (Table~\ref{tab:matched_proxy_ladders}). Live budgets include selection on 5,000 images and exclude one-time distillation and teacher training.

\subsection{How Should DD Methods Report Accuracy?}
\label{sec:reporting}

Section~\ref{sec:hp_sensitivity} showed that the training configuration moves the accuracy of a distilled dataset more than the choice of DD method does. The same runs show what a reported number measures (Figure~\ref{fig:reporting} in Appendix~\ref{app:reporting}; a recipe is one sampled configuration). First, it reflects the tuning budget: the best of 10 random recipes is about 3 points (ConvNet) or 8 points (ResNet-18 with KD) below the best of 300, a dependence that reporting accuracy against the number of recipes tried would make visible~\citep{dodge2019show}. Second, a single recipe cannot rank methods: scored under one recipe each, as in a table that collects numbers from different papers, methods agree with the fully tuned leaderboard at a Kendall's $\tau$~\citep{kendall1938new} of only 0.1. Ten recipes shared by all methods, with each method at its best, reach 0.78 (ConvNet) and 0.61 (ResNet-18 with KD), as much as twenty to thirty recipes drawn separately per method, because the shared draw affects all methods alike.

We therefore recommend that DD methods
\begin{enumerate}[label=(\roman*),leftmargin=2.2em,nosep]
    \item report the best and the median accuracy over $k \geq 10$ recipes drawn with a fixed seed from a published search space and shared by all methods;
    \item select the reported recipe on a validation split of the real training data and state the tuning compute;
    \item state the training budget in processed images and report at the budget that the claim is about;
    \item report the accuracy under the best full-data recipe, which a practitioner obtains without re-tuning; and
    \item report the full-data regret of the selected recipe, which measures consistency at the top and is free on benchmark datasets, where the shared recipes are part of the full-data sweep.
\end{enumerate}

\section{Conclusion}
DataDistillBed evaluates dataset distillation beyond final accuracy by measuring whether distilled datasets preserve the model-selection decisions made on full data. Our results show that DD delivers on its promise only in part. At matched training budgets, distilled data do not yet replace the full dataset, and their accuracy depends strongly on the training recipe. As proxies for search in the evaluated CNN pipelines, they rank training hyperparameters largely as the full dataset does, mostly through the learning rate and the optimizer, but architectures less faithfully. Because the most accurate distilled data are not always the most consistent, consistency is a necessary complement to accuracy when judging whether DD is useful for practical acceleration.

Our study is limited to image classification, two search spaces and selection among a few hundred sampled configurations; ImageNet-1K is covered by fewer configurations and only by ResNet-based methods, and the search costs we report exclude the one-time cost of distillation. Future work should test non-CNN pipelines and the role of normalization statistics, scale this testbed to broader tasks, incorporate adaptive hyperparameter-search procedures, and develop DD methods that optimize ranking consistency directly rather than treating it as a byproduct of accuracy.

\renewcommand{\bibfont}{\small}
\bibliographystyle{plainnat}
\bibliography{main}

\newpage
\appendix
\section{Reproduction of Existing Dataset-Distillation Methods}
\label{app:reproducibility}

This section documents our reproduction of prior dataset-distillation (DD)
methods before they are used in the testbed. The goal of this
stage is not to reproduce our full testbed pipeline, but to obtain a faithful
distilled training set for each method and to check that training on
that distilled set reaches a reasonable accuracy compared with the method's
reported number. Only after this reproduction check do we use the distilled data
as the proxy dataset in the ranking-consistency experiments.

\subsection{General Reproduction Protocol}

For each method, we follow the closest available official implementation. We
prefer the authors' released distilled images when they are provided, because
this removes unnecessary variation from the synthesis stage. If released images
are unavailable but synthesis scripts are provided, we run the authors'
distillation code with their recommended hyperparameters and record the
evaluation accuracy produced during that run. If neither distilled data nor a
faithful synthesis procedure is available for a dataset/IPC pair, that pair is
excluded from the testbed rather than approximated with a different setting.

The reproduced data are then converted into the unified DataDistillBed loader format. For
tensor-based methods, this usually means storing \texttt{images\_best.pt} and
\texttt{labels\_best.pt}, or method-specific image/label tensors. For
image-folder methods with soft labels, such as CV-DD, G-VBSM, SRe$^2$L, SC-DD, and
WMDD, we keep the image folders together with the FKD, mixup, cutmix, or soft
label files expected by the original method.

\subsection{Reported vs. Reproduced Accuracy}

Table~\ref{tab:reported_reproduced_acc} summarizes the reproduction sanity
checks for CIFAR-10, CIFAR-100, and Tiny-ImageNet. Each cell is
\emph{reproduced accuracy / reported accuracy}, in percent. The reproduced
value is the accuracy obtained in our reproduction or our closest DataDistillBed
evaluation setting; the reported value is the number from the corresponding
original method paper or released README. A dash means that either the
dataset/IPC pair was not evaluated by the original method in our testbed
scope, or we did not find the corresponding reproduced/result record in the
local artifact.

\begin{table*}[t]
\centering
\caption{\textbf{Reported vs. reproduced DD accuracy.} Values are reproduced /
reported Top-1 accuracy (\%). Missing entries indicate that the local
DataDistillBed artifact does not contain a corresponding comparison record.}
\label{tab:reported_reproduced_acc}
\small
\setlength{\tabcolsep}{4pt}
\resizebox{\textwidth}{!}{%
\begin{tabular}{l ccc ccc ccc}
\toprule
Method & \multicolumn{3}{c}{CIFAR-10} & \multicolumn{3}{c}{CIFAR-100} & \multicolumn{3}{c}{Tiny-ImageNet} \\
\cmidrule(lr){2-4}\cmidrule(lr){5-7}\cmidrule(lr){8-10}
& IPC 1 & IPC 10 & IPC 50 & IPC 1 & IPC 10 & IPC 50 & IPC 1 & IPC 10 & IPC 50 \\
\midrule
ATT
& 45.98 / 48.3 & 64.26 / 67.7 & 61.73 / 74.5
& 16.88 / 26.1 & 37.06 / 44.2 & 44.23 / 51.2
& -- & -- & -- \\
CV-DD
& 26.11 / 27.4 & 46.28 / 54.7 & 70.58 / 76.9
& 18.95 / 16.5 & 57.66 / 61.8 & 64.17 / 69.4
& 15.15 / 20.1 & 49.36 / 53.0 & 55.61 / 61.2 \\
DC
& 30.23 / 28.3 & 50.27 / 44.9 & 53.05 / 53.9
& 14.56 / 12.8 & 25.78 / 25.2 & 19.19 / --
& -- & -- & -- \\
DM
& 25.79 / 26.0 & 48.30 / 48.9 & 61.19 / 63.0
& 9.22 / 11.4 & 28.76 / 29.7 & 43.25 / 43.6
& -- & -- & -- \\
DSA
& 29.95 / 28.8 & 50.37 / 52.1 & 60.69 / 60.6
& 14.86 / 13.9 & 30.93 / 32.3 & 43.03 / 42.8
& -- & -- & -- \\
FreD
& 59.46 / 60.6 & 69.99 / 70.3 & 74.75 / 75.8
& 34.31 / 34.6 & 38.73 / 42.7 & 47.53 / 47.8
& 17.53 / 19.2 & -- / 24.2 & -- / 26.4 \\
G-VBSM
& 18.71 / -- & 53.82 / 53.5 & 80.62 / 59.2
& 27.82 / 25.9 & 59.70 / 59.5 & 65.27 / 65.0
& -- & -- & 48.01 / 47.6 \\
MTT
& 45.69 / 46.3 & 63.03 / 65.3 & 69.66 / 71.6
& 22.08 / 24.3 & 37.44 / 40.1 & 45.86 / 47.7
& 9.26 / 8.8 & 20.30 / 23.2 & 28.37 / 28.0 \\
NCFM
& 47.91 / 49.5 & 69.68 / 71.8 & 76.88 / 77.4
& 30.68 / 34.4 & 49.01 / 48.7 & 54.15 / 54.7
& 14.05 / 18.2 & 23.63 / 26.8 & 25.74 / 29.6 \\
SC-DD
& 17.26 / -- & 40.05 / -- & 75.81 / --
& 12.63 / -- & 42.70 / -- & 46.01 / 53.4
& -- & -- / 31.6 & -- / 45.9 \\
SRe$^2$L
& 18.46 / -- & -- / -- & 77.75 / --
& 11.02 / -- & 45.00 / 23.48 & 49.44 / 51.35
& -- & -- & 40.96 / 41.1 \\
TESLA
& 45.48 / 48.5 & 56.91 / 66.4 & 64.67 / 72.6
& 15.27 / 24.8 & 32.60 / 41.7 & 44.12 / 47.9
& 4.55 / -- & 14.11 / -- & 26.35 / -- \\
WMDD
& 24.40 / -- & 41.02 / -- & 78.06 / --
& 14.64 / -- & 45.74 / -- & 48.13 / --
& -- & -- & 44.25 / -- \\
\bottomrule
\end{tabular}%
}
\end{table*}

Several entries show substantial gaps between the reproduced value and the
reported number. We keep these values in the table rather than filtering them
out, because the reproduced data used by DataDistillBed must be auditable even
when it does not exactly match the original report.

\subsection{ConvNet-Based Reproductions}

\paragraph{DC, DM, and DSA-style methods.}
For the classical ConvNet-based methods, we use the DatasetCondensation-style entry
points in DataDistillBed: \texttt{main.py} for gradient-matching style methods and
\texttt{main\_DM.py} for distribution matching. These scripts generate
synthetic tensors and report accuracy during generation. Example commands are:
\begin{verbatim}
python main.py --dataset CIFAR10 --model ConvNet --ipc 10 \
  --save_path /path/to/DD_data/CIFAR10_10_DC \
  --data_path /path/to/data --num_eval 3

python main_DM.py --dataset CIFAR100 --model ConvNet --ipc 50 \
  --dsa_strategy color_crop_cutout_flip_scale_rotate --init real \
  --lr_img 1 --num_exp 5 --num_eval 3 \
  --save_path /path/to/DD_data/DM_cifar100_ipc50 \
  --data_path /path/to/data
\end{verbatim}

\paragraph{MTT and TESLA.}
For trajectory-matching methods, we follow the official two-stage workflow:
first generate expert trajectories on the full dataset, then distill
synthetic images by matching student training trajectories to the experts. The
copied MTT README recommends 100 ConvNet experts trained for 50 epochs, e.g.
\begin{verbatim}
python buffer.py --dataset=CIFAR100 --model=ConvNet \
  --train_epochs=50 --num_experts=100 --zca \
  --buffer_path=/path/to/buffer --data_path=/path/to/data
\end{verbatim}
The TESLA README follows the same structure but uses TESLA's constant-memory
distillation. Its example CIFAR commands include IPC 1 on CIFAR-10 and IPC 50 on
CIFAR-100. The downstream wrappers in DataDistillBed evaluate consistency on CIFAR-10 data already synthesized by TESLA.

\paragraph{ATT.}
ATT is the one method for which DataDistillBed contains local generation logs. The ATT
README gives the exact commands used for CIFAR-10 and CIFAR-100. The local
wandb summaries show completed CIFAR-10 generation runs:
\begin{center}
\begin{tabular}{lccc}
\toprule
Condition & Iterations & Accuracy & EMA accuracy \\
\midrule
CIFAR-10, IPC 1 & 6000 & 45.25 & 45.75 \\
CIFAR-10, IPC 10 & 60000 & 65.15 & 66.08 \\
CIFAR-10, IPC 50 & partial/local logs & 47.12--47.86 & 48.06--49.05 \\
\bottomrule
\end{tabular}
\end{center}
These numbers are generation-time ConvNet evaluations from ATT's original
logging.

\paragraph{FreD and NCFM.}
For FreD and NCFM, we use the authors' released code and/or released condensed
tensors rather than reimplementing the synthesis objective. The FreD README
reports ConvNet/TM accuracies for CIFAR-10, CIFAR-100, Tiny-ImageNet, and
related low-resolution settings; the CIFAR and Tiny-ImageNet reported values are
used as the target sanity range when checking our reproduced or downloaded data.
For CIFAR-100 at IPC 10 and 50, we use 1,024 frequency coefficients per channel.
NCFM provides both training scripts and downloadable condensed datasets. In DataDistillBed, NCFM evaluation is configured by
files such as \texttt{NCFM\_cifar10.json}, \texttt{NCFM\_cifar100.json}, and
\texttt{NCFM\_TinyImageNet200.json}. The loader decodes NCFM tensors before
passing them to the unified evaluator, because NCFM's effective IPC is a storage
or compressed-domain budget rather than a raw image count identical to DC/DM.

\subsection{ResNet-Based Reproductions}

\paragraph{SRe$^2$L and SC-DD.}
For SRe$^2$L-family methods, we follow the squeeze--recover--relabel--validate
pipeline described in the copied SRe$^2$L and SC-DD README files. For CIFAR-100,
the SRe$^2$L README reports a 200-epoch ResNet-18 squeeze model with
78.72\% top-1 accuracy before recovery. For Tiny-ImageNet, the README provides
download links for released IPC 50 and IPC 100 distilled images. The DataDistillBed
wrapper \texttt{tools/tiny/sre2l.sh} evaluates the released Tiny-ImageNet
SRe$^2$L IPC 50 data with knowledge distillation using
\texttt{tools/configs/low\_res\_r18\_sre2l-default.json}.

SC-DD follows the same broad structure but uses self-supervised compression
before recovery. Its README documents CIFAR-100 recovery and relabel commands.
In our testbed, SC-DD is included where compatible reproduced data and relabel
artifacts are available; otherwise it is omitted rather than approximated from
SRe$^2$L.

\paragraph{CV-DD and G-VBSM.}
CV-DD and G-VBSM provide released distilled images and soft-label/relabel
artifacts. We therefore treat them primarily as data-ingestion reproductions:
download the authors' released images, organize them in the expected folder
layout, and keep the FKD paths aligned with the images. DataDistillBed configuration
files such as \texttt{CVDD\_cifar10\_ipc10.json},
\texttt{CVDD\_TinyImageNet200\_ipc50.json}, and
\texttt{GVBSM\_cifar100\_ipc50.json} store the corresponding \texttt{fkd\_path}
and gradient-accumulation settings. The G-VBSM README reports strong official
targets such as 38.7\% on CIFAR-100 IPC 10 and 47.6\% on Tiny-ImageNet IPC 50,
which serve as sanity checks for the downloaded and relabeled data.

\paragraph{WMDD.}
WMDD is evaluated as a ResNet-based method. Its DataDistillBed
configuration files under \texttt{tools/configs/tricks/} and
\texttt{tools/configs/reproduce/} force a ResNet-family student and
knowledge-distillation evaluation.

\subsection{From Reproduced Data to Consistency Evaluation}

After a method's distilled set passes the reproduction sanity check, DataDistillBed
evaluates it with the same downstream protocol as the full dataset. The
scripts in \texttt{tools/cifar10/}, \texttt{tools/tiny/}, and
\texttt{tools/imagenette/} call \texttt{domainbed.scripts.sweep} with matched
\texttt{hparams\_seed} and \texttt{trial\_seed}. The outputs are stored in
\texttt{DD\_domainbed\_results} in the original experiment setup. The helper
\texttt{tools/collect2.sh} then compares a full-data result directory with
a reproduced-distilled-data result directory to compute accuracy and rank
correlation.

Thus the reproduction stage has two checks. First, the method's own code should
produce a distilled set whose training accuracy is close to the method's
reported result. Second, the DataDistillBed wrapper should be able to train downstream
models on that reproduced set without changing the method-specific data format
or soft-label assumptions. Only the second output is used for the consistency
metrics in the main paper.

\section{Evaluation Metrics}
\label{app:evaluation_metrics}

We assess consistency by comparing the accuracy rankings induced by the distilled and full datasets with four complementary metrics that target different questions: global agreement and the utility of a short actionable list. For all top-$k$ metrics we report $k=10$, which provides a practical shortlist size while yielding stable estimates across seeds.

\textbf{Spearman's rank correlation.} Our primary metric~\citep{spearman1904proof} measures whether the distilled ranking preserves the pairwise order of configurations from the full-data ranking. It is invariant to monotone transformations of accuracy and ranges in $[-1,1]$ (1: perfect agreement; 0: no monotonic relation; $-1$: perfect inverse). Hence, it reflects global ranking consistency across the entire search space.

\textbf{NDCG@k.} Normalized Discounted Cumulative Gain~\citep{jarvelin2002cumulated} treats the full-data accuracies as relevance scores and evaluates how well the distilled top-$k$ orders the most promising configurations:
\begin{equation}
\text{NDCG@}k = \frac{\text{DCG@}k}{\text{IDCG@}k}, \quad \text{DCG@}k = \sum_{i=1}^{k} \frac{\text{rel}_i}{\log_2(i+1)},
\end{equation}
where $\text{rel}_i$ is the full-data accuracy of the configuration ranked at position $i$ by the distilled dataset. High NDCG@k means the distilled list places truly strong configurations near the top (larger discount for lower ranks).

\textbf{Overlap@k.} The set-level hit rate
$|\text{Top}_k^{\text{distilled}} \cap \text{Top}_k^{\text{full}}| / k$
measures how many of the truly best $k$ configurations are recovered, ignoring their internal order.

\textbf{MRR@k.} Mean Reciprocal Rank~\citep{craswell2009mean} of the distilled top-$k$ under the full-data ranking,
\begin{equation}
\text{MRR@}k = \frac{1}{k} \sum_{i=1}^{k} \frac{1}{r_i},
\end{equation}
where $r_i$ is the position in the full-data ranking of the $i$-th distilled top-$k$ item. Larger values indicate that the distilled picks tend to appear very early in the true ranking; since the $k$ picks are distinct, the maximum is $H_k/k$ with $H_k$ the $k$-th harmonic number (0.29 for $k=10$), reached when the distilled top-$k$ coincides with the full-data top-$k$.

Collectively, these metrics capture global ranking agreement, precision at top positions, and quality of individual top choices.

\section{Hyperparameter Search Space}
\label{app:tricks_search_space}

The hyperparameter search space in DataDistillBed is designed to cover training choices
that are commonly tuned in practical image-classification pipelines while still
remaining fully bounded and auditable. Table~\ref{tab:tricks_search_space}
gives the search space used in our experiments. Continuous
variables are sampled from bounded uniform or log-uniform distributions;
categorical variables are sampled from explicit finite sets.

The categorical options are standard techniques from the image-classification
literature. The optimizers are SGD, averaged SGD~\citep{asgd}, Adam~\citep{adam},
AdamW~\citep{adamw} and NAdam~\citep{nadam}, all taken from the shared
implementation; \texttt{cosine} is the cosine annealing schedule
of~\citet{sgdr}, applied without restarts, and the linear warm-up follows the gradual
scheme of~\citet{warmup}. The augmentation policies are DSA~\citep{DSA},
crop-and-flip, AutoAugment~\citep{autoaugment}, and Rand\-Augment~\citep{randaugment}
combined with random erasing~\citep{randomerasing}; the batch-level mixing
options are mixup~\citep{mixup} and CutMix~\citep{cutmix}; and label smoothing
follows~\citet{labelsmoothing}.

\begin{table*}[!htb]
\centering
\caption{\textbf{Hyperparameter search space in DataDistillBed.} Defaults are used when \texttt{hparams\_seed=0}; random values are generated deterministically from \texttt{hparams\_seed} and \texttt{trial\_seed}. Log-uniform notation means sampling uniformly in the exponent.}
\label{tab:tricks_search_space}
\scriptsize
\setlength{\tabcolsep}{3pt}
\renewcommand{\arraystretch}{1.17}
\begin{tabular}{p{0.22\textwidth} p{0.09\textwidth} p{0.31\textwidth} >{\raggedright\arraybackslash\leavevmode}p{0.30\textwidth}}
\toprule
Hyperparameter & Default & Search domain & Role in training \\
\midrule
\texttt{lr} & $5\times10^{-3}$ & $5\times10^{u}$, $u\sim\mathcal{U}[-5,-1]$; range $[5\times10^{-5},5\times10^{-1}]$ & Base learning rate. Constant warm-up can scale this value by 0.01, so the effective range is $[5\times10^{-7},5\times10^{-1}]$. \\
\texttt{optim} & \texttt{adamw} & \{\texttt{adam}, \texttt{sgd}, \texttt{asgd}, \texttt{adamw}, \texttt{nadam}\} & Optimizer family. \\
\texttt{batch\_size} & 256 & $\lfloor 2^{u}\rfloor$, $u\sim\mathcal{U}[7,11]$; range 128--2048 & Mini-batch size. \\
\texttt{scheduler} & \texttt{cosine} & \{\texttt{steplr}, \texttt{cosine}, \texttt{polynomiallr}, \texttt{linearlr}, \texttt{constant}\} & Learning-rate decay policy, defined over the full training length. \\
\texttt{use\_warm\_up} & \texttt{True} & \{\texttt{True}, \texttt{False}\} & Enables a warm-up phase; the decay policy then starts after warm-up and keeps the full training length as its horizon. \\
\texttt{warm\_up\_ratio} & 0.05 & $\mathcal{U}[0.01,0.20]$ & Fraction of training assigned to warm-up. \\
\texttt{lr\_warmup\_method} & \texttt{linear} & \{\texttt{linear}, \texttt{constant}\} & \texttt{linear}: the learning rate rises linearly from 0.01 towards the base value during warm-up; \texttt{constant}: starts at 0.01 of the base rate. An integer milestone $m=\max(1,\mathrm{ratio}\times\mathrm{epochs})$ restores the base rate. A fractional milestone, which almost all sampled ratios give, retains the 0.01 multiplier for the entire run. \\
\texttt{weight\_decay} & $10^{-4}$ & $10^{u}$, $u\sim\mathcal{U}[-6,-2]$; range $[10^{-6},10^{-2}]$ & ASGD receives the sampled decay via parameter groups with \texttt{no\_bias\_decay=True}. Otherwise the sampled decay is omitted. ASGD retains its default \texttt{lambd}. \\
\texttt{no\_bias\_decay} & \texttt{True} & \{\texttt{True}, \texttt{False}\} & Excludes bias and normalization parameters from weight decay. \\
\texttt{KD\_temperature} & 5 & integers in \{1,\ldots,20\} & Temperature for distillation soft targets. \\
\texttt{augment\_type} & \texttt{none} & \{\texttt{none}, \texttt{dsa}, \texttt{CropFlip}, \texttt{AutoAug}, \texttt{RandAugErasing}\} & Image augmentation policy. \\
\texttt{mix\_type} & \texttt{None} & \{\texttt{mixup}, \texttt{cutmix}, \texttt{mixup\_or\_cutmix}, \texttt{None}\} & Batch-level mixing augmentation. \\
\texttt{use\_label\_smoothing} & \texttt{True} & \{\texttt{True}, \texttt{False}\} & Enables label smoothing. \\
\texttt{label\_smoothing} & 0.2 & $\mathcal{U}[0.1,0.5]$ & Smoothing coefficient when enabled. \\
\texttt{use\_amp} & \texttt{False} & \{\texttt{True}, \texttt{False}\} & Mixed-precision training switch. \\
\bottomrule
\end{tabular}
\end{table*}

For a fair comparison, all methods in the same family and dataset share
the same sampled hyperparameter space. Method-specific JSON configs only fix
compatibility constraints such as whether a method belongs to the ConvNet-based or
ResNet-based family; they do not give one DD method a larger
tuning space than another method in the same family. Unless otherwise stated, we
sample 100 \texttt{hparams\_seed} values per condition. On ImageNet-1K, every run on either side trains with mixed precision, and Table~\ref{tab:tricks_highres} ranks the configurations of the three trial seeds together; the default configuration, which the three seeds share, enters once, with the mean accuracy of its three runs. 

\paragraph{Why this search space is bounded.}
A possible concern is that optimizer and learning-rate choices are ``not well
limited''. We address this by bounding every continuous knob and enumerating
every categorical knob. The base learning rate spans four orders of magnitude,
from $5\times10^{-5}$ to $5\times10^{-1}$, which is deliberately broad enough
to include conservative AdamW-style settings and aggressive SGD-style settings;
the constant warm-up variant extends the effective range down to
$5\times10^{-7}$, so part of the space trains too slowly to be useful at our
budgets, as in a realistic search. Similarly, the optimizer set is not
open-ended: it contains five widely used first-order optimizers available in the
shared implementation. The purpose of DataDistillBed is not to find the
globally best optimizer ever proposed, but to test whether a distilled dataset
preserves the ranking of realistic training configurations under a controlled,
identical space. Table~\ref{tab:shortlist_sensitivity} gives the retrospective shortlist sensitivity with the full-pool oracle held fixed.

\paragraph{Design choices.}

\textbf{Q: Does the wide learning-rate interval make the testbed noisy?}
\textbf{A:} The interval is intentionally log-uniform because learning rates act
multiplicatively. Collapsed runs are part of realistic hyperparameter search; on the
higher-resolution datasets, where they are most frequent, we additionally report
$\rho_{\mathrm{v}}$ over the configurations that train on the full data
(Table~\ref{tab:tricks_highres}), to avoid inflated agreement from configurations
that fail on both full and distilled data.

\textbf{Q: Learning rate, optimizer, and batch size are strongly coupled. Why does DataDistillBed define them as separate search dimensions?}
\textbf{A:} We agree that these hyperparameters interact. In practice, however, no one knows in advance which learning-rate, optimizer, and batch-size combination will be optimal for a given dataset, architecture, and distilled-data method. That uncertainty is exactly why this remains a hyperparameter search problem. DataDistillBed \textbf{does not assume} that learning rate, optimizer, and batch size act independently in the final training outcome; it only parameterizes the search space along interpretable axes so that configurations can be sampled, evaluated, and ranked. The resulting sampled point is still a joint configuration, e.g., a specific optimizer with a specific learning rate and batch size. Our consistency metric then asks whether the distilled dataset preserves the ranking of these joint configurations compared with the full dataset.

\textbf{Q: Could a method look bad only because its favorite optimizer is
missing?}
\textbf{A:} This risk is reduced by using the same optimizer set for all methods
in the same family. Adding method-specific optimizers would confound proxy
quality with extra tuning privilege. Our question is whether the distilled data
ranks a common engineering search space consistently with the full data.

\textbf{Q: Why include Adam variants and SGD in the same space?}
\textbf{A:} The decomposition in Figure~\ref{fig:decomposition} shows that
\texttt{optim}, alone and in combination with the learning rate, is a dominant
factor of the ranking. Excluding optimizer would hide an important source of practical
variation; including a finite optimizer set lets us measure whether distilled
datasets preserve that sensitivity.

\textbf{Q: Are knowledge distillation and model family extra advantages for
ResNet-based methods?}
\textbf{A:} They are treated as family-level constraints rather than per-method
bonuses. ConvNet-based methods are evaluated with ConvNet-style training, while
ResNet-based methods are evaluated with ResNet-18 and teacher supervision
because those methods depend on teacher-provided labels or features.
Comparisons are therefore made within matched families and datasets.

\section{Budget-Matched Comparison: Protocol, Numbers and Checks}
\label{app:budget_matched}

\begin{figure*}[!htbp]
  \centering
  \includegraphics[width=\linewidth]{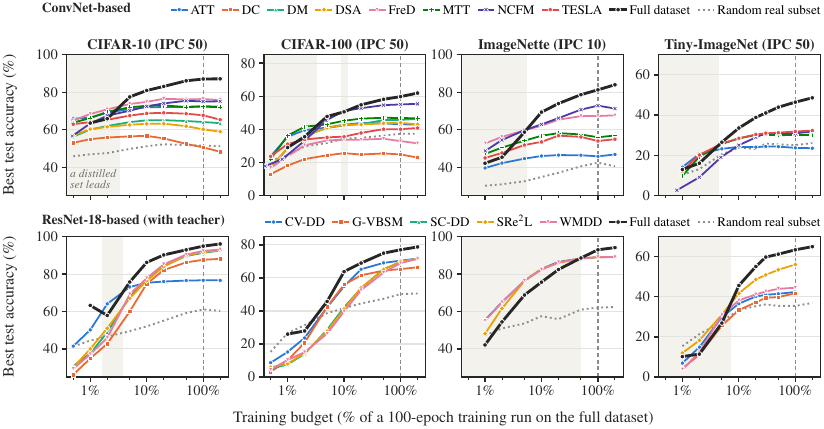}
  \caption{\textbf{The budget-matched comparison by method.} Same runs and axes as Figure~\ref{fig:acc_imgs}, one panel per dataset and model family, every method with its own color and marker. Shading marks the budgets at which some distilled set beats the full dataset; the dashed line marks 100\%, one 100-epoch run on the full dataset. The distilled sets of the ResNet-based methods are trained with the method's teacher, which the axis does not count. The numbers are in Tables~\ref{tab:budget_cifar10} to~\ref{tab:budget_imagenette}.}
  \label{fig:acc_imgs_grid}
\end{figure*}

\paragraph{Budgets.} Figure~\ref{fig:acc_imgs} compares distilled data and the full dataset at equal numbers of processed training images. A budget of $b$ full-data epochs corresponds to $b \times N$ images, where $N$ is the size of the full training set (50{,}000 for CIFAR-10 and CIFAR-100, 100{,}000 for Tiny-ImageNet, 9{,}469 for ImageNette), so a distilled set of $n$ images is trained for $bN/n$ epochs. Figures~\ref{fig:acc_imgs} and~\ref{fig:acc_imgs_grid} show this budget as $b\%$ of a 100-epoch training run on the full dataset; the tables keep full-data epochs. For FreD and NCFM, $n$ is the number of decoded images (for example 2{,}000 on CIFAR-10 at IPC 50), so their position on the axis is their real cost. Budgets follow a 1-2-5 grid from 0.5 (distilled data only) to 200 full-data epochs, to 100 for the ResNet-based sets on Tiny-ImageNet. Every budget is a separate run from scratch with a learning-rate schedule set for that budget; no point is a checkpoint of a longer run. Figure~\ref{fig:acc_imgs_grid} shows the same runs by method, and Tables~\ref{tab:budget_cifar10} to~\ref{tab:budget_imagenette} give the numbers.

\newpage
\paragraph{Configurations.} Each point reports the best final test accuracy over 10 hyperparameter configurations that were fixed before the runs. On CIFAR they were taken from our earlier sweeps of 300 configurations per setting: for a distilled set, the five best at the longest swept budget and the five best at the shortest, and, beyond the longest swept budget, the ten best of the longest sweep; for the full dataset, the two best at each of the seven swept budgets (1 to 100 epochs). On ImageNette, where no such sweeps exist, 40 to 44 candidate configurations per curve (the most frequent ones in the CIFAR lists) were run at 5 and 20 full-data epochs, and the lists were chosen from those runs in the same way. The statistic is an oracle, since the maximum is taken on the test set, and it is applied identically to distilled and full data.

\paragraph{What the axis does not count.} The axis counts training images, not compute. The ResNet-based methods train their distilled sets with online knowledge distillation from the method's teacher, which adds one teacher forward pass per batch (24 to 43 percent more time per image in our measurements); the full dataset and the random subset are trained without a teacher. The cost of producing the distilled set and of training the teacher is not counted either. All three omissions favor the distilled sets. For SRe$^2$L, SC-DD and WMDD on CIFAR the original teacher checkpoint was no longer available; we use a public ResNet-18 teacher trained with the same recipe (95.0 and 78.4 percent test accuracy on CIFAR-10 and CIFAR-100) and, for SRe$^2$L, images regenerated with the released recovery script.

\paragraph{Official budgets.} Table~\ref{tab:official_budgets} places the evaluation protocol of each method on the axis of Figure~\ref{fig:acc_imgs} (the triangles there), at the IPCs shown. The number of epochs comes from the paper where it states it (SRe$^2$L, SC-DD, CV-DD and G-VBSM) and otherwise from the default settings of the released code, which we checked at a fixed commit (the shared DatasetCondensation code for DC, DSA and DM, and the repository of each other method). Of the 36 settings, 32 lie beyond the last budget at which a distilled set of the same family beats the full dataset, and 11 amount to at least one 100-epoch run: eight to exactly one (1{,}000 epochs on a set a tenth the size of the training set) and three to more than two (FreD on CIFAR-100 and Tiny-ImageNet, NCFM on CIFAR-100). The exceptions are DC and CV-DD on CIFAR-10, at 3\% against crossovers at 3.4\% and 3.8\%, and CV-DD and WMDD on ImageNette, at 3.2\%, where the distilled sets trained with a teacher lead up to 50\%. The ResNet-based methods also train their teachers on the full dataset, which none of these budgets counts; CV-DD, for example, trains a committee of five models on CIFAR-100 for 200 epochs each.

\paragraph{Checks.} Table~\ref{tab:budget_checks} compares the runs of the grid with the sweeps of 300 configurations. Runs whose configuration and budget also exist in the sweeps reproduce them to $-0.14$ points on average without a teacher and $+0.08$ points with one. At the budgets covered by the sweeps, the best of the 10 fixed configurations matches the best of all 300 to $+0.08$ and $-0.20$ points on average. The grid includes 4{,}991 completed runs. On CIFAR and ImageNette, 3 diverged and 3 crashed (a step schedule whose step size is zero at budgets of one or two epochs); the affected points are the best of the remaining configurations.

\clearpage
\begin{table*}[!htbp]
\centering
\small
\setlength{\tabcolsep}{0pt}
\caption{\textbf{Official evaluation budgets at the IPCs of Figure~\ref{fig:acc_imgs}.} Epochs of training on the distilled set in each method's own protocol and, in parentheses, the same budget in percent of a 100-epoch run on the full dataset, the unit of Figure~\ref{fig:acc_imgs} (decoded images counted for FreD and NCFM). Source: P, stated in the paper; C, only in the released code. --: setting not reported by the method. Last row: the budget up to which the best distilled set of each family beats the full dataset in Figure~\ref{fig:acc_imgs} (ConvNet-based / ResNet-based).}
\label{tab:official_budgets}
\begin{tabular*}{\textwidth}{@{\extracolsep{\fill}} l c c c c c @{}}
\toprule
Method & Source & CIFAR-10 & CIFAR-100 & ImageNette & Tiny-ImageNet \\
 & & IPC 50 & IPC 50 & IPC 10 & IPC 50 \\
\midrule
\multicolumn{6}{@{}l}{\textit{ConvNet-based methods}} \\
DC        & C & 300 (3.0\%) & -- & -- & -- \\
DSA       & C & 1000 (10\%) & 1000 (100\%)$^{a}$ & -- & -- \\
DM        & C & 1000 (10\%) & 1000 (100\%) & -- & 1000 (100\%) \\
MTT       & C & 1000 (10\%) & 1000 (100\%) & 1000 (11\%) & 1000 (100\%) \\
TESLA     & C & 1000 (10\%) & 1000 (100\%) & -- & -- \\
ATT       & C & 1000 (10\%) & 1000 (100\%) & 1000 (11\%) & -- \\
FreD      & C & 1000 (40\%) & 1000 (256\%) & 1000 (42\%) & 1000 (320\%)$^{b}$ \\
NCFM      & C & 2000 (80\%) & 2000 (800\%) & 2000 (84\%) & 40 (16\%)$^{c}$ \\
\midrule
\multicolumn{6}{@{}l}{\textit{ResNet-based methods}} \\
SRe$^2$L  & P & -- & 400 (40\%) & -- & 100 (10\%) \\
SC-DD     & P & -- & 200 (20\%) & -- & 500 (50\%) \\
CV-DD     & P & 300 (3.0\%)$^{d}$ & 300 (30\%)$^{d}$ & 300 (3.2\%) & 300 (30\%) \\
G-VBSM    & P & 1000 (10\%) & 1000 (100\%) & -- & 100 (10\%) \\
WMDD      & C & -- & -- & 300 (3.2\%)$^{e}$ & 300 (30\%)$^{e}$ \\
\midrule
\multicolumn{2}{@{}l}{A distilled set wins up to} & 3.4\% / 3.8\% & 11.6\% / never & 5.5\% / 50\% & 4.4\% / 7.2\% \\
\bottomrule
\end{tabular*}
\par\smallskip
\parbox{\textwidth}{\footnotesize $^{a}$DSA does not report CIFAR-100 at IPC 50; the number is from the DM paper (same authors), which ran the released DSA code. $^{b}$Decoding factor 3.2 as stated in the paper; its hyperparameter table and code imply a different one. $^{c}$The released configuration, committed after the paper. $^{d}$CV-DD's main table; its long-training rows on CIFAR use 1000 epochs. $^{e}$The paper keeps the settings of SRe$^2$L; the released code trains for 300 epochs.}
\end{table*}

\begin{table*}[!htbp]
\centering
\footnotesize
\setlength{\tabcolsep}{4pt}
\caption{\textbf{Numbers behind the budget-matched figure, CIFAR-10 (IPC 50).} Best final test accuracy (\%) over the 10 fixed configurations of each curve; every budget is a separate run from scratch. Budgets are in full-data epochs (one epoch = 50{,}000 training images). Bold: the best distilled set of the family at that budget. ResNet-based distilled sets train with their method's teacher; full data and the random subset do not.}
\label{tab:budget_cifar10}
\begin{tabular*}{\textwidth}{@{\extracolsep{\fill}} l *{9}{r}}
\toprule
Training budget (full-data epochs) & 0.5 & 1 & 2 & 5 & 10 & 20 & 50 & 100 & 200 \\
\midrule
\multicolumn{10}{l}{\textit{ConvNet}} \\
Full dataset & -- & 63.6 & 65.9 & 77.5 & 81.0 & 83.1 & 86.1 & 87.1 & 87.2 \\
Random real subset & 45.8 & 46.9 & 47.5 & 49.8 & 51.2 & 52.2 & 51.8 & 51.5 & 51.3 \\
ATT & \textbf{65.8} & 66.5 & 69.0 & 71.1 & 72.0 & 72.1 & 72.2 & 72.6 & 72.3 \\
DC & 53.0 & 55.0 & 55.8 & 56.5 & 56.7 & 55.4 & 52.5 & 50.6 & 48.2 \\
DM & 56.3 & 60.1 & 62.0 & 64.1 & 65.0 & 65.1 & 64.6 & 64.1 & 63.5 \\
DSA & 57.0 & 60.3 & 61.5 & 62.6 & 63.2 & 63.2 & 61.9 & 60.2 & 59.0 \\
FreD & 64.7 & \textbf{68.4} & \textbf{70.9} & \textbf{73.7} & \textbf{74.9} & \textbf{76.5} & \textbf{76.2} & \textbf{76.4} & \textbf{75.9} \\
MTT & 63.8 & 66.2 & 69.6 & 72.0 & 72.8 & 73.0 & 72.1 & 72.3 & 72.0 \\
NCFM & 56.6 & 63.3 & 67.5 & 70.2 & 72.5 & 74.1 & 75.5 & 75.1 & 75.2 \\
TESLA & 63.0 & 64.1 & 65.3 & 67.5 & 68.7 & 69.0 & 68.6 & 67.7 & 65.4 \\
\midrule
\multicolumn{10}{l}{\textit{ResNet-18 (low resolution)}} \\
Full dataset & -- & 63.3 & 57.9 & 75.8 & 86.2 & 90.2 & 93.0 & 94.9 & 96.1 \\
Random real subset & 41.3 & 44.5 & 46.6 & 49.5 & 52.1 & 55.1 & 59.2 & 61.1 & 60.4 \\
CV-DD & \textbf{41.5} & \textbf{50.2} & \textbf{64.1} & \textbf{73.1} & 75.4 & 76.0 & 76.5 & 76.7 & 76.6 \\
G-VBSM & 26.2 & 34.9 & 42.8 & 60.0 & 74.8 & 82.2 & 86.2 & 87.6 & 88.1 \\
SC-DD & 30.9 & 37.6 & 48.9 & 68.0 & 77.1 & 84.5 & 89.6 & 91.3 & 92.6 \\
SRe$^2$L & 30.1 & 40.0 & 51.1 & 67.1 & 76.5 & 83.9 & 90.0 & 91.7 & 92.7 \\
WMDD & 29.4 & 37.2 & 45.9 & 69.2 & \textbf{77.8} & \textbf{85.2} & \textbf{90.4} & \textbf{92.4} & \textbf{93.2} \\
\bottomrule
\end{tabular*}
\end{table*}

\begin{table*}[!htbp]
\centering
\footnotesize
\setlength{\tabcolsep}{4pt}
\caption{\textbf{Numbers behind the budget-matched figure, CIFAR-100 (IPC 50).} Best final test accuracy (\%) over the 10 fixed configurations of each curve; every budget is a separate run from scratch. Budgets are in full-data epochs (one epoch = 50{,}000 training images). Bold: the best distilled set of the family at that budget. ResNet-based distilled sets train with their method's teacher; full data and the random subset do not.}
\label{tab:budget_cifar100}
\begin{tabular*}{\textwidth}{@{\extracolsep{\fill}} l *{9}{r}}
\toprule
Training budget (full-data epochs) & 0.5 & 1 & 2 & 5 & 10 & 20 & 50 & 100 & 200 \\
\midrule
\multicolumn{10}{l}{\textit{ConvNet}} \\
Full dataset & -- & 28.9 & 35.4 & 47.7 & 50.5 & 54.8 & 58.1 & 59.7 & 61.9 \\
Random real subset & 20.9 & 24.2 & 29.6 & 31.7 & 34.2 & 34.8 & 36.1 & 37.2 & 37.2 \\
ATT & \textbf{23.6} & 35.4 & 39.4 & 40.9 & 42.7 & 43.7 & 43.5 & 43.0 & 42.8 \\
DC & 12.8 & 17.9 & 21.9 & 24.2 & 25.5 & 24.6 & 25.3 & 24.7 & 22.8 \\
DM & 16.7 & 28.4 & 35.9 & 40.8 & 42.3 & 43.1 & 45.5 & 45.7 & 46.2 \\
DSA & 17.1 & 28.7 & 36.0 & 40.8 & 42.6 & 42.9 & 43.5 & 43.9 & 42.9 \\
FreD & 16.5 & 23.7 & 30.2 & 33.2 & 33.7 & 33.7 & 34.2 & 32.8 & 31.4 \\
MTT & 21.8 & \textbf{36.1} & \textbf{41.5} & 43.0 & 45.1 & 46.4 & 46.9 & 46.8 & 46.6 \\
NCFM & 17.7 & 21.8 & 33.0 & \textbf{45.3} & \textbf{51.1} & \textbf{52.7} & \textbf{54.5} & \textbf{55.0} & \textbf{55.3} \\
TESLA & 23.6 & 31.0 & 33.8 & 35.0 & 35.5 & 37.7 & 40.0 & 40.0 & 40.7 \\
\midrule
\multicolumn{10}{l}{\textit{ResNet-18 (low resolution)}} \\
Full dataset & -- & 26.0 & 27.9 & 45.8 & 63.8 & 69.0 & 75.0 & 77.1 & 78.8 \\
Random real subset & 15.3 & 26.7 & 31.4 & 38.7 & 41.7 & 44.5 & 47.4 & 50.2 & 50.6 \\
CV-DD & \textbf{8.7} & \textbf{15.2} & \textbf{23.7} & 42.2 & 54.9 & \textbf{65.3} & \textbf{69.1} & \textbf{70.5} & 71.7 \\
G-VBSM & 3.2 & 10.1 & 20.8 & \textbf{42.5} & \textbf{56.0} & 61.6 & 64.4 & 65.4 & 66.5 \\
SC-DD & 5.0 & 7.6 & 14.0 & 28.6 & 42.2 & 53.7 & 65.3 & 69.5 & \textbf{71.8} \\
SRe$^2$L & 5.9 & 8.1 & 14.6 & 27.7 & 41.2 & 54.0 & 65.1 & 70.0 & 71.6 \\
WMDD & 4.4 & 10.3 & 15.1 & 26.2 & 39.7 & 52.6 & 63.3 & 69.0 & 71.5 \\
\bottomrule
\end{tabular*}
\end{table*}

\begin{table*}[!htbp]
\centering
\footnotesize
\setlength{\tabcolsep}{4pt}
\caption{\textbf{Numbers behind the budget-matched figure, Tiny-ImageNet (IPC 50).} Best final test accuracy (\%) over the 10 fixed configurations of each curve; every budget is a separate run from scratch. Budgets are in full-data epochs (one epoch = 100{,}000 training images). Bold: the best distilled set of the family at that budget. ResNet-based distilled sets train with their method's teacher; full data and the random subset do not.}
\label{tab:budget_tiny}
\begin{tabular*}{\textwidth}{@{\extracolsep{\fill}} l *{9}{r}}
\toprule
Training budget (full-data epochs) & 1 & 2 & 5 & 10 & 20 & 30 & 50 & 100 & 200 \\
\midrule
\multicolumn{10}{l}{\textit{ConvNetD4}} \\
Full dataset & 12.8 & 16.0 & 26.5 & 33.5 & 38.8 & 41.0 & 43.9 & 46.4 & 48.6 \\
Random real subset & 10.2 & 13.1 & 20.4 & 23.7 & 23.1 & 25.8 & 25.3 & 25.0 & 26.0 \\
ATT & \textbf{14.0} & \textbf{20.6} & 23.2 & 24.1 & 24.0 & 24.3 & 24.2 & 23.6 & 23.4 \\
MTT & 9.7 & 19.2 & 25.6 & 28.3 & 30.1 & 30.0 & 30.0 & 30.0 & 30.1 \\
NCFM & 2.5 & 9.0 & 18.9 & 24.9 & 28.9 & \textbf{31.0} & 30.8 & 30.9 & 31.8 \\
TESLA & 12.1 & 20.1 & \textbf{25.8} & \textbf{28.4} & \textbf{30.3} & 30.9 & \textbf{31.2} & \textbf{31.8} & \textbf{32.3} \\
\midrule
\multicolumn{10}{l}{\textit{ResNet-18 (low resolution)}} \\
Full dataset & 10.2 & 11.5 & 26.9 & 45.6 & 55.1 & 59.8 & 61.3 & 63.4 & 65.0 \\
Random real subset & 15.4 & 21.4 & 27.7 & 33.5 & 35.3 & 36.2 & 35.5 & 35.5 & 37.0 \\
CV-DD & 7.0 & 14.9 & 29.8 & 36.6 & 40.2 & 41.0 & 41.5 & 42.4 & -- \\
G-VBSM & 4.3 & 11.2 & 25.6 & 33.4 & 37.3 & 39.5 & 39.8 & 41.8 & -- \\
SRe$^2$L & \textbf{12.0} & \textbf{18.3} & \textbf{31.1} & \textbf{41.7} & \textbf{48.6} & \textbf{51.0} & \textbf{53.5} & \textbf{56.1} & -- \\
WMDD & 3.8 & 12.3 & 30.9 & 38.2 & 41.2 & 42.7 & 44.0 & 44.5 & -- \\
\bottomrule
\end{tabular*}
\end{table*}

\begin{table*}[!htbp]
\centering
\footnotesize
\setlength{\tabcolsep}{4pt}
\caption{\textbf{Numbers behind the budget-matched figure, ImageNette (IPC 10).} Best final test accuracy (\%) over the 10 fixed configurations of each curve; every budget is a separate run from scratch. Budgets are in full-data epochs (one epoch = 9{,}469 training images). Bold: the best distilled set of the family at that budget. ResNet-based distilled sets train with their method's teacher; full data and the random subset do not.}
\label{tab:budget_imagenette}
\begin{tabular*}{\textwidth}{@{\extracolsep{\fill}} l *{8}{r}}
\toprule
Training budget (full-data epochs) & 1 & 2 & 5 & 10 & 20 & 50 & 100 & 200 \\
\midrule
\multicolumn{9}{l}{\textit{ConvNetD5 (128 px)}} \\
Full dataset & 42.1 & 45.3 & 58.7 & 69.4 & 74.0 & 78.7 & 81.3 & 84.0 \\
Random real subset & 30.1 & 30.9 & 32.5 & 34.8 & 37.0 & 40.5 & 42.4 & 40.5 \\
ATT & 39.6 & 42.2 & 44.6 & 46.0 & 46.5 & 46.4 & 45.8 & 46.8 \\
FreD & \textbf{52.7} & \textbf{56.1} & 59.7 & 62.1 & 65.4 & 67.3 & 67.3 & 67.7 \\
MTT & 47.1 & 50.4 & 54.2 & 56.8 & 58.2 & 57.5 & 56.0 & 56.9 \\
NCFM & 48.7 & 54.5 & \textbf{59.7} & \textbf{62.9} & \textbf{66.2} & \textbf{70.7} & \textbf{72.9} & \textbf{71.3} \\
TESLA & 44.9 & 47.6 & 51.8 & 53.5 & 56.8 & 56.2 & 54.0 & 54.9 \\
\midrule
\multicolumn{9}{l}{\textit{ResNet-18 (224 px)}} \\
Full dataset & 42.2 & 54.5 & 68.8 & 75.7 & 82.5 & 88.6 & 93.0 & 94.1 \\
Random real subset & 47.2 & 51.0 & 53.6 & 57.5 & 56.0 & 61.0 & 62.1 & 62.4 \\
CV-DD & \textbf{55.6} & 64.9 & 76.5 & 82.8 & \textbf{86.6} & 88.3 & 89.0 & 89.1 \\
SRe$^2$L & 48.2 & 61.6 & 76.3 & \textbf{82.8} & 85.8 & \textbf{88.6} & 88.9 & \textbf{89.2} \\
WMDD & 55.1 & \textbf{65.0} & \textbf{76.5} & 82.3 & 86.3 & 88.3 & \textbf{89.1} & 89.1 \\
\bottomrule
\end{tabular*}
\end{table*}

\begin{table*}[!htbp]
\centering
\footnotesize
\caption{\textbf{Checks of the budget-matched protocol on CIFAR.} Left: every run whose configuration and budget also exist in the 300-configuration sweeps, its final accuracy minus that of the sweep run, in points. Right: at the budgets that the sweeps cover, the best of the 10 fixed configurations minus the best of all 300. Runs without a teacher: the ConvNet-based sets and the full dataset. Across all 85 long-budget points of the CIFAR grid, the winner came 61 times from ranks 1 to 5 of its candidate list, 15 times from ranks 6 and 7, and 9 times from ranks 8 to 10.}
\label{tab:budget_checks}
\setlength{\tabcolsep}{3pt}
\begin{tabular*}{\textwidth}{@{\extracolsep{\fill}} l rrrr rrrr}
\toprule
 & \multicolumn{4}{c}{Same configuration, run $-$ sweep} & \multicolumn{4}{c}{Best of 10 $-$ best of 300} \\
\cmidrule(lr){2-5} \cmidrule(lr){6-9}
Group & pairs & mean & s.e. & $\leq$1 pt & points & mean & median & range \\
\midrule
Runs without a teacher & 885 & $-0.14$ & 0.07 & 83\% & 89 & $+0.08$ & $+0.09$ & $-2.6$ to $+2.1$ \\
ResNet-based sets, with teacher & 200 & $+0.08$ & 0.12 & 61\% & 20 & $-0.20$ & $0.00$ & $-2.0$ to $+1.6$ \\
\bottomrule
\end{tabular*}
\end{table*}

\clearpage
\section{The ResNet-Based Methods Without Their Teacher}
\label{app:hard_labels}

The five ResNet-based methods are evaluated with knowledge distillation from a teacher pretrained on the full training set (Section~\ref{sec:testbed}), the ConvNet-based methods without one. To put the two families on one footing, and to separate what the distilled images contribute to consistency from what the teacher contributes, every ResNet-based distilled set is evaluated a second time with hard labels: the ResNet-18 trains with cross-entropy on the labels of the distilled image folders and no teacher, under the same 300 sampled configurations, seeds, training lengths and full-data partners as the KD runs of Table~\ref{tab:tricks_main} and Figure~\ref{fig:consistency_trend} (the distillation temperature of the search space then has no effect). Diverged runs are kept at their recorded accuracy, as everywhere in the paper (at most 6 percent of a setting). Tiny-ImageNet has one trial seed, as in Table~\ref{tab:tricks_main}. WMDD distills Tiny-ImageNet at 224$\times$224 pixels, which the 64-px student of the other methods downsamples, so it is also evaluated with a 224-px student and the stem of its official code. The CV-DD Tiny-ImageNet archive numbers its classes in the order of the dataset's class list rather than that of the test set, which the hard labels follow (its KD runs take no labels from the folders).

\begin{table}[htbp]
\centering
\caption{\textbf{The ResNet-based block of Table~\ref{tab:tricks_main} under hard labels.} HPO consistency of the five ResNet-based methods at IPC 50 when the ResNet-18 trains on the distilled images with their hard labels and no teacher, as the ConvNet-based methods of Table~\ref{tab:tricks_main} are trained: Spearman's $\rho$ over all configurations; NDCG, Overlap (Ovl.) and MRR over the ten best. Same configurations, seeds, training lengths and full-data partners as Table~\ref{tab:tricks_main} (means over three trial seeds on CIFAR, std of $\rho$ at most 0.09; one seed on Tiny-ImageNet). WMDD on Tiny-ImageNet: the common 64-px student (row WMDD) and a 224-px student with the stem of its official code (last row). Bold: best of the five in the column.}
\label{tab:hard_main}
\small
\setlength{\tabcolsep}{0pt}
\renewcommand{\arraystretch}{1.1}
\begin{tabular*}{\textwidth}{@{\extracolsep{\fill}} l *{4}{c} @{\hspace{5pt}} *{4}{c} @{\hspace{5pt}} *{4}{c} @{}}
\toprule
 & \multicolumn{4}{c}{CIFAR-10} & \multicolumn{4}{c}{CIFAR-100} & \multicolumn{4}{c}{Tiny-ImageNet} \\
\cmidrule(lr){2-5} \cmidrule(lr){6-9} \cmidrule(l){10-13}
Method & $\rho$ & NDCG & Ovl. & MRR & $\rho$ & NDCG & Ovl. & MRR & $\rho$ & NDCG & Ovl. & MRR \\
\midrule
\multicolumn{13}{@{}l}{\textit{ResNet-based methods} (ResNet-18, trained on the hard labels without a teacher)} \\
CV-DD                  & 0.700 & 0.954 & 0.20 & 0.070 & 0.740 & 0.846 & 0.23 & 0.102 & 0.843 & \textbf{0.973} & \textbf{0.80} & \textbf{0.282} \\
G-VBSM                 & 0.737 & 0.946 & 0.23 & 0.089 & 0.845 & \textbf{0.924} & \textbf{0.47} & \textbf{0.194} & 0.836 & 0.845 & 0.20 & 0.075 \\
SC-DD                  & 0.753 & \textbf{0.961} & \textbf{0.33} & 0.097 & 0.833 & 0.884 & 0.33 & 0.113 & -- & -- & -- & -- \\
SRe$^2$L               & 0.730 & 0.941 & 0.17 & 0.058 & 0.844 & 0.873 & 0.37 & 0.151 & 0.921 & 0.964 & 0.70 & 0.253 \\
WMDD                   & \textbf{0.762} & 0.953 & 0.30 & \textbf{0.099} & \textbf{0.870} & 0.921 & 0.43 & 0.169 & \textbf{0.941} & 0.957 & 0.60 & 0.255 \\
WMDD, 224-px student   & -- & -- & -- & -- & -- & -- & -- & -- & 0.908 & 0.974 & 0.70 & 0.275 \\
\bottomrule
\end{tabular*}
\end{table}

\begin{table}[t]
\centering
\caption{\textbf{Consistency and accuracy with hard labels and with the teacher.} Spearman's $\rho$ with the full-data ranking and the best final test accuracy (\%) over the configurations of a setting, under hard labels (hard) and with knowledge distillation from the teacher (KD; the runs behind Table~\ref{tab:tricks_main} and Figure~\ref{fig:consistency_trend}), at 350 epochs on CIFAR and 300 on Tiny-ImageNet (IPC 50, 64-px student). Both protocols train the same configurations with the same seeds. Chance accuracy: 10, 1 and 0.5 percent.}
\label{tab:hard_ipc}
\small
\setlength{\tabcolsep}{0pt}
\renewcommand{\arraystretch}{1.1}
\begin{tabular*}{\textwidth}{@{\extracolsep{\fill}} l c *{4}{c} @{\hspace{5pt}} *{4}{c} @{\hspace{5pt}} *{4}{c} @{}}
\toprule
 & & \multicolumn{4}{c}{CIFAR-10} & \multicolumn{4}{c}{CIFAR-100} & \multicolumn{4}{c}{Tiny-ImageNet} \\
\cmidrule(lr){3-6} \cmidrule(lr){7-10} \cmidrule(l){11-14}
 & & \multicolumn{2}{c}{$\rho$} & \multicolumn{2}{c}{Best acc.} & \multicolumn{2}{c}{$\rho$} & \multicolumn{2}{c}{Best acc.} & \multicolumn{2}{c}{$\rho$} & \multicolumn{2}{c}{Best acc.} \\
\cmidrule(lr){3-4} \cmidrule(lr){5-6} \cmidrule(lr){7-8} \cmidrule(lr){9-10} \cmidrule(lr){11-12} \cmidrule(l){13-14}
Method & IPC & hard & KD & hard & KD & hard & KD & hard & KD & hard & KD & hard & KD \\
\midrule
CV-DD      &  1 & 0.57 & 0.58 & 26.2 & 32.7 & 0.70 & 0.75 & 7.6 & 16.3 & -- & -- & -- & -- \\
           & 10 & 0.71 & 0.63 & 38.2 & 50.8 & 0.77 & 0.79 & 18.8 & 48.6 & -- & -- & -- & -- \\
           & 50 & 0.70 & 0.65 & 42.0 & 70.5 & 0.74 & 0.81 & 24.4 & 68.2 & 0.84 & 0.86 & 24.5 & 39.9 \\
\addlinespace[1.5pt]
G-VBSM     &  1 & 0.55 & 0.46 & 24.4 & 20.2 & 0.69 & 0.78 & 6.3 & 12.6 & -- & -- & -- & -- \\
           & 10 & 0.66 & 0.55 & 31.7 & 36.1 & 0.81 & 0.79 & 13.8 & 48.1 & -- & -- & -- & -- \\
           & 50 & 0.74 & 0.63 & 36.7 & 51.2 & 0.84 & 0.85 & 25.1 & 63.6 & 0.84 & 0.87 & 9.2 & 36.9 \\
\addlinespace[1.5pt]
SC-DD      &  1 & 0.46 & 0.59 & 17.2 & 22.4 & 0.71 & 0.80 & 4.3 & 11.2 & -- & -- & -- & -- \\
           & 10 & 0.70 & 0.69 & 25.9 & 34.7 & 0.81 & 0.83 & 9.7 & 33.7 & -- & -- & -- & -- \\
           & 50 & 0.75 & 0.73 & 32.6 & 59.7 & 0.83 & 0.86 & 14.9 & 60.8 & -- & -- & -- & -- \\
\addlinespace[1.5pt]
SRe$^2$L   &  1 & 0.55 & 0.59 & 19.6 & 23.3 & 0.75 & 0.80 & 4.4 & 12.0 & -- & -- & -- & -- \\
           & 10 & 0.66 & 0.67 & 25.5 & 36.9 & 0.79 & 0.82 & 10.9 & 33.6 & -- & -- & -- & -- \\
           & 50 & 0.73 & 0.70 & 31.6 & 63.0 & 0.84 & 0.86 & 18.3 & 61.6 & 0.92 & 0.87 & 17.6 & 51.0 \\
\addlinespace[1.5pt]
WMDD       &  1 & 0.57 & 0.60 & 20.8 & 22.4 & 0.73 & 0.79 & 4.2 & 10.8 & -- & -- & -- & -- \\
           & 10 & 0.71 & 0.65 & 23.2 & 33.5 & 0.81 & 0.82 & 9.2 & 34.4 & -- & -- & -- & -- \\
           & 50 & 0.76 & 0.71 & 29.6 & 61.4 & 0.87 & 0.86 & 19.5 & 60.8 & 0.94 & 0.89 & 13.3 & 40.6 \\
\bottomrule
\end{tabular*}
\end{table}

\paragraph{HPO consistency.} Table~\ref{tab:hard_main} is the ResNet-based block of Table~\ref{tab:tricks_main} under hard labels, and Table~\ref{tab:hard_ipc} gives Spearman's $\rho$ and the best accuracy under both protocols at every IPC. The teacher carries the accuracy: without it, the best of the 300 configurations falls from 51 to 71 percent to 30 to 42 on CIFAR-10 at IPC 50, from 61 to 68 to 15 to 25 on CIFAR-100 and from 37 to 51 to 9 to 25 on Tiny-ImageNet, and the median configuration stays below 9 percent on CIFAR-100 and 4 percent on Tiny-ImageNet. Across settings with a KD counterpart, $\rho$ against the full data changes by $0.00$ on average (14 settings up, 20 down), by at most 0.11 at IPC 10 and 50 and by 0.13 in one setting at IPC 1. The direction depends on the dataset and the IPC: on CIFAR-10, hard labels raise $\rho$ by 0.05 on average at IPC 10 and 50 (9 of 10 settings) and lower it by 0.03 at IPC 1; on CIFAR-100, they lower it by 0.07 at IPC 1 and by 0.01 to 0.02 at IPC 10 and 50; on Tiny-ImageNet, the four settings split two and two. The correlation over the configurations that train on the full data, $\rho_{\mathrm{v}}$ of Table~\ref{tab:tricks_highres}, gives the same picture, except that on CIFAR-100 it is 0.04 to 0.09 lower under hard labels at every IPC. The two evaluations rank the same configurations alike, at $\rho$ 0.75 to 0.90 between them at IPC 50 and 0.56 to 0.93 overall, and the method order barely moves: CV-DD has the most accurate configuration in six of the seven dataset and IPC groups under either protocol. Under hard labels, the ResNet-based sets rank the configurations about as well as the ConvNet-based sets on CIFAR-100 ($\rho$ 0.74 to 0.87 against 0.84 to 0.95) and Tiny-ImageNet (0.84 to 0.94 against 0.84 to 0.93), and less well on CIFAR-10 (0.70 to 0.76 against 0.82 to 0.91). Two cautions apply. At IPC 1 on CIFAR-10, every hard-label run of SC-DD and SRe$^2$L and all but three of WMDD stay below twice the chance accuracy, and so do 96 percent or more of their KD runs, so the correlations there record which configurations fail on both sides rather than the order among configurations that train. And the Tiny-ImageNet settings rest on one seed, where differences of 0.05 are within noise.

\begin{figure*}[t]
  \centering
  \includegraphics[width=\linewidth]{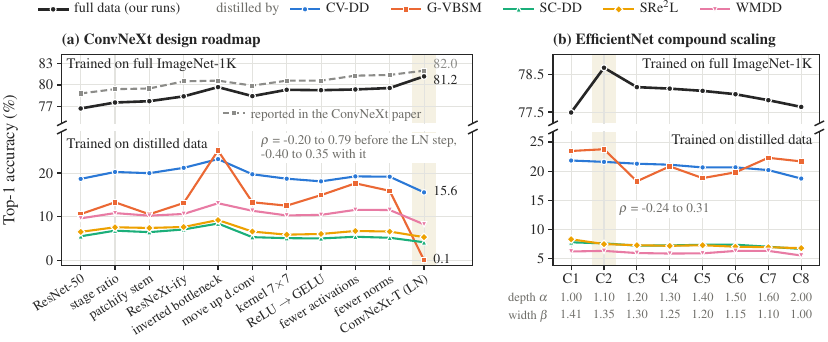}
  \caption{\textbf{The case studies without the teacher.} Figure~\ref{fig:case_studies} for the five distilled sets trained on their folder labels with no teacher; the full-data runs are the same. (a)~Along the ConvNeXt roadmap, every series still drops at the LN step and ranks the inverted bottleneck first, but tracks the earlier stages less closely than with the teacher. (b)~Across the EfficientNet scaling configurations, the order of the eight configurations is not recovered. $\rho$: Spearman correlation with our full-data runs (range over the five DD methods).}
  \label{fig:case_studies_hard}
\end{figure*}

\paragraph{Case studies.} Figure~\ref{fig:case_studies_hard} repeats Figure~\ref{fig:case_studies} for the five sets trained on their folder labels, with the same full-data runs as the reference, and Table~\ref{tab:case_studies_hard} lists the accuracies. The hard-label roadmap series keep the recipe of the KD runs (300 epochs, AdamW, an effective batch of 4{,}096) but accumulate it over 256$\times$16 micro-batches (1024$\times$4 or 512$\times$8 with the teacher); the scaling series use the released trainer's recipe (300 epochs, AdamW, batch 128$\times$8, label smoothing 0.1, one seed). Without the teacher, the distilled sets reach 4 to 25 percent along the roadmap, against 50 to 62 with it before the LN step. Two things survive the change of labels: every series still drops at the LayerNorm step (by 1 to 16 points, G-VBSM to chance), so the collapse in Figure~\ref{fig:case_studies}a is not a teacher effect, and all five series rank the inverted bottleneck first. The agreement along the ten BatchNorm stages, however, is weaker and uneven without the teacher, $\rho$ from $-0.20$ to $0.79$ against 0.75 to 0.89 with it. For EfficientNet, the eight configurations spread over 1 to 6 points per series, their order is not recovered ($\rho$ from $-0.24$ to $0.31$ against 0.60 to 0.93 with the teacher), and the best configuration is C1 for CV-DD, SC-DD and SRe$^2$L, C2 for G-VBSM and C7 for WMDD (level with C2 within 0.01 points). The selection of C2 by every series in Figure~\ref{fig:case_studies}b therefore depends on the soft labels; in both protocols it rests on single runs whose margins are under a point.

\begin{table}[t]
\centering
\caption{\textbf{Accuracies behind Figure~\ref{fig:case_studies_hard}.} Final top-1 accuracy (\%) on the ImageNet-1K validation set of the full-data runs (as in Figure~\ref{fig:case_studies}) and of the hard-label runs on the five distilled sets. WMDD's final stage under the official ConvNeXt-T class, the model of its KD endpoint in Figure~\ref{fig:case_studies}, reaches 9.5.}
\label{tab:case_studies_hard}
\small
\setlength{\tabcolsep}{0pt}
\renewcommand{\arraystretch}{1.05}
\begin{tabular*}{\textwidth}{@{\extracolsep{\fill}} l c c c c c c @{}}
\toprule
 & Full data & CV-DD & G-VBSM & SC-DD & SRe$^2$L & WMDD \\
\midrule
\multicolumn{7}{@{}l}{\textit{(a) ConvNeXt design roadmap}} \\
ResNet-50                    & 76.7 & 18.7 & 10.6 & 5.6 & 6.6 & 9.6 \\
stage ratio                  & 77.5 & 20.3 & 13.3 & 6.8 & 7.6 & 10.9 \\
patchify stem                & 77.7 & 20.0 & 10.6 & 6.5 & 7.5 & 10.3 \\
ResNeXt-ify                  & 78.4 & 21.2 & 13.2 & 7.1 & 7.7 & 10.7 \\
inverted bottleneck          & 79.7 & 23.2 & 25.2 & 8.5 & 9.3 & 13.1 \\
move up d.conv               & 78.4 & 19.7 & 13.3 & 5.3 & 6.6 & 11.4 \\
kernel $7{\times}7$          & 79.3 & 18.7 & 12.6 & 5.1 & 5.9 & 10.3 \\
ReLU $\rightarrow$ GELU      & 79.3 & 18.1 & 15.0 & 5.1 & 6.1 & 10.4 \\
fewer activations            & 79.4 & 19.2 & 17.7 & 5.4 & 6.8 & 11.6 \\
fewer norms                  & 79.6 & 19.2 & 15.9 & 5.2 & 6.6 & 11.6 \\
ConvNeXt-T (LN)              & 81.2 & 15.6 & 0.1 & 4.2 & 5.3 & 8.3 \\
\midrule
\multicolumn{7}{@{}l}{\textit{(b) EfficientNet compound scaling}} \\
C1 & 77.5 & 21.8 & 23.5 & 7.8 & 8.3 & 6.3 \\
C2 & 78.7 & 21.6 & 23.8 & 7.6 & 7.5 & 6.4 \\
C3 & 78.2 & 21.3 & 18.3 & 7.3 & 7.3 & 6.0 \\
C4 & 78.1 & 21.1 & 20.8 & 7.3 & 7.2 & 5.9 \\
C5 & 78.1 & 20.7 & 18.8 & 7.4 & 7.3 & 5.9 \\
C6 & 78.0 & 20.7 & 19.8 & 7.4 & 7.1 & 6.3 \\
C7 & 77.8 & 20.2 & 22.3 & 7.1 & 7.0 & 6.4 \\
C8 & 77.6 & 18.7 & 21.7 & 6.7 & 6.8 & 5.6 \\
\bottomrule
\end{tabular*}
\end{table}

\section{NATS-Bench Results}
\label{app:nats}

Table~\ref{tab:cifar_nats} extends Table~\ref{tab:nas} for every method and IPC. In the NATS-Bench sweep, each sampled configuration fixes one topology together with two training switches, DSA augmentation (on in 48 percent of the configurations) and mixup (on in 33 percent), drawn independently of the architecture. We draw 100 configurations per trial seed and train the distilled sets for 400 epochs at IPC 1 and 200 epochs at IPC 10 and 50, and the full data for 30 epochs. DSA raises the accuracy of a run on distilled data by 4 points in the median setting (up to 16) and mixup by 1.5 points, while both lower that of the 30-epoch run on the full data, by 3.0 and 3.1 points on CIFAR-10 and by 4.9 and 5.5 points on CIFAR-100; together the two switches explain about half of the rank variance of a distilled-data sweep (interquartile range 41 to 65 percent) but 9 to 18 percent of that of the full data. The consistency $\rho$ of Table~\ref{tab:nas} therefore ranks architectures within each of the four (DSA, mixup) settings, which hold about 36, 32, 16 and 16 configurations per trial seed, and averages the four Spearman correlations with these counts as weights.

\clearpage
\begin{table*}[!htbp]
\centering
\footnotesize
\setlength{\tabcolsep}{5pt}
\renewcommand{\arraystretch}{0.87}
\caption{\textbf{NATS-Bench consistency on CIFAR-100 and CIFAR-10.} Spearman correlation between the rankings on distilled and on full data, mean over three trial seeds: $\rho$ as in Table~\ref{tab:nas}, within the four switch settings; $\rho_{\mathrm{joint}}$ over all configurations of a trial seed; $\rho_{\mathrm{plain}}$ and $\rho_{\mathrm{DSA}}$ within the configurations trained with neither switch and with DSA alone. For FreD and NCFM, IPC is the equivalent storage budget. CIFAR-100 NCFM at IPC 50 has a single trial seed (97 configurations), and CIFAR-100 CV-DD at IPC 50 was trained without knowledge distillation.}
\label{tab:cifar_nats}
\begin{tabular*}{\textwidth}{@{\extracolsep{\fill}} l c  *{4}{c}  *{4}{c} }
\toprule
Method & IPC
  & \multicolumn{4}{c}{CIFAR-100}
  & \multicolumn{4}{c}{CIFAR-10} \\
\cmidrule(lr){3-6} \cmidrule(lr){7-10}
  &  & $\rho$ & $\rho_{\mathrm{joint}}$ & $\rho_{\mathrm{plain}}$ & $\rho_{\mathrm{DSA}}$
      & $\rho$ & $\rho_{\mathrm{joint}}$ & $\rho_{\mathrm{plain}}$ & $\rho_{\mathrm{DSA}}$ \\
\midrule
         & 1  &  0.206 & -0.118 & -0.068 &  0.312 &  0.222 & -0.039 & -0.136 &  0.529 \\
ATT      & 10 &  0.590 &  0.143 &  0.530 &  0.582 & -0.061 & -0.157 & -0.040 & -0.277 \\
         & 50 &  0.629 &  0.207 &  0.464 &  0.936 &  0.552 &  0.299 &  0.261 &  0.726 \\
\addlinespace[1pt]
         & 1  &  0.226 &  0.038 &  0.063 &  0.309 &  0.013 & -0.121 & -0.132 &  0.117 \\
CV-DD    & 10 &  0.376 &  0.171 &  0.142 &  0.555 &  0.168 & -0.015 &  0.062 &  0.366 \\
         & 50 &  0.747 &  0.165 &  0.611 &  0.885 &  0.304 & -0.009 &  0.032 &  0.612 \\
\addlinespace[1pt]
         & 1  &  0.172 & -0.149 & -0.251 &  0.408 &  0.092 & -0.113 & -0.344 &  0.339 \\
DC       & 10 &  0.179 & -0.166 & -0.137 &  0.079 &  0.208 & -0.053 & -0.277 &  0.416 \\
         & 50 &  0.059 & -0.339 &  0.117 & -0.308 &  0.234 & -0.065 & -0.266 &  0.400 \\
\addlinespace[1pt]
         & 1  & -0.098 & -0.302 & -0.117 & -0.124 & -0.271 & -0.377 & -0.217 & -0.427 \\
DM       & 10 &  0.273 &  0.121 &  0.083 &  0.106 &  0.124 & -0.067 & -0.210 &  0.222 \\
         & 50 &  0.598 &  0.204 &  0.104 &  0.902 &  0.396 &  0.213 &  0.020 &  0.665 \\
\addlinespace[1pt]
         & 1  &  0.263 & -0.087 & -0.096 &  0.487 &  0.185 & -0.049 & -0.218 &  0.393 \\
DSA      & 10 &  0.649 &  0.370 &  0.548 &  0.621 &  0.284 &  0.060 & -0.110 &  0.415 \\
         & 50 &  0.515 &  0.124 &  0.288 &  0.674 &  0.379 &  0.216 &  0.011 &  0.599 \\
\addlinespace[1pt]
         & 1  &  0.653 &  0.098 &  0.712 &  0.481 &  0.343 &  0.005 & -0.043 &  0.621 \\
FreD     & 10 &  0.503 &  0.143 &  0.175 &  0.693 & \textbf{0.661} &  0.204 &  0.446 &  0.772 \\
         & 50 &  0.414 &  0.112 & -0.118 &  0.907 &  0.541 &  0.170 &  0.431 &  0.810 \\
\addlinespace[1pt]
         & 1  &  0.153 &  0.041 & -0.038 &  0.233 & -0.214 & -0.262 & -0.408 & -0.138 \\
G-VBSM   & 10 &  0.411 &  0.347 &  0.261 &  0.473 &  0.023 & -0.150 & -0.163 &  0.083 \\
         & 50 & \textbf{0.947} &  0.858 &  0.941 &  0.937 &  0.320 &  0.129 &  0.165 &  0.461 \\
\addlinespace[1pt]
         & 1  &  0.302 & -0.156 &  0.119 &  0.348 & -0.092 & -0.183 & -0.282 & -0.014 \\
MTT      & 10 &  0.515 &  0.146 &  0.285 &  0.569 &  0.310 & -0.013 & -0.069 &  0.493 \\
         & 50 &  0.444 &  0.135 & -0.030 &  0.878 &  0.507 &  0.191 &  0.140 &  0.703 \\
\addlinespace[1pt]
         & 1  &  0.253 & -0.039 & -0.145 &  0.324 &  0.095 & -0.089 & -0.134 &  0.175 \\
NCFM     & 10 &  0.361 &  0.065 & -0.271 &  0.849 &  0.265 &  0.127 & -0.225 &  0.605 \\
         & 50 &  0.240 & -0.171 & -0.506 &  0.825 &  0.399 &  0.170 & -0.229 &  0.885 \\
\addlinespace[1pt]
         & 1  &  0.158 & -0.118 & -0.056 &  0.195 &  0.160 & -0.069 & -0.325 &  0.545 \\
SC-DD    & 10 &  0.440 &  0.203 &  0.352 &  0.540 &  0.305 &  0.018 &  0.090 &  0.343 \\
         & 50 &  0.749 &  0.306 &  0.499 &  0.905 &  0.551 &  0.126 &  0.448 &  0.581 \\
\addlinespace[1pt]
         & 1  &  0.299 &  0.008 &  0.061 &  0.499 &  0.056 & -0.093 & -0.140 &  0.129 \\
SRe$^2$L & 10 &  0.472 &  0.348 &  0.371 &  0.602 &  0.290 &  0.013 &  0.021 &  0.389 \\
         & 50 &  0.749 &  0.422 &  0.540 &  0.904 &  0.544 &  0.152 &  0.503 &  0.563 \\
\addlinespace[1pt]
         & 1  &  0.356 & -0.014 &  0.078 &  0.480 &  0.014 & -0.155 & -0.232 &  0.012 \\
TESLA    & 10 &  0.407 &  0.158 &  0.091 &  0.600 &  0.314 & -0.011 & -0.028 &  0.517 \\
         & 50 &  0.234 & -0.151 & -0.274 &  0.775 &  0.519 &  0.303 &  0.251 &  0.685 \\
\addlinespace[1pt]
         & 1  &  0.269 & -0.003 &  0.013 &  0.451 & -0.197 & -0.293 & -0.439 & -0.068 \\
WMDD     & 10 &  0.472 &  0.424 &  0.375 &  0.572 &  0.264 & -0.106 &  0.034 &  0.484 \\
         & 50 &  0.779 &  0.503 &  0.586 &  0.913 &  0.521 &  0.266 &  0.445 &  0.619 \\
\bottomrule
\end{tabular*}
\end{table*}

\section{EfficientNet Scaling Configurations}
\label{app:case_studies}

Table~\ref{tab:scaling_configs} lists the eight configurations of Figure~\ref{fig:EfficientNet_consistency_result}. All are derived from EfficientNet-B0 at its native resolution ($\gamma = 1$) and trade width for depth; $\alpha\beta^2$ stays between 1.94 and 2.03, the constraint of compound scaling~\citep{efficientnet}.

\begin{table}[!htbp]
  \centering
  \caption{Scaling configurations for compound scaling coefficients in EfficientNet experiments.}
  \label{tab:scaling_configs}
  \small\renewcommand{\arraystretch}{0.92}
  \begin{tabular}{lccc}
    \toprule
    Index & $\alpha$ (depth) & $\beta$ (width) & $\gamma$ (resolution) \\
    \midrule
    C1  & 1.00 & 1.41 & 1.00 \\
    C2  & 1.10 & 1.35 & 1.00 \\
    C3  & 1.20 & 1.30 & 1.00 \\
    C4  & 1.30 & 1.25 & 1.00 \\
    C5  & 1.40 & 1.20 & 1.00 \\
    C6  & 1.50 & 1.15 & 1.00 \\
    C7  & 1.60 & 1.10 & 1.00 \\
    C8  & 2.00 & 1.00 & 1.00 \\
    \bottomrule
  \end{tabular}
\end{table}

\clearpage
\section{Live Run of the Ladder}
\label{app:live_ladder}
Section~\ref{sec:search} also runs the ladder live on CIFAR-100 (Table~\ref{tab:live_ladder}). MTT and WMDD were chosen before the live run. Averaged over the nine budgets of Figure~\ref{fig:search}, MTT has the lowest simulated ladder regret of the ConvNet-based methods on CIFAR-100 (0.93 points against 1.40 to 2.29) and WMDD the second lowest of the ResNet-based methods (2.92 points; 2.50 to 3.76 over the five). Each pool holds 300 configurations newly drawn from the search space of the pipeline. Random search, successive halving and the ladder spend their budgets under the cost model of the simulation, and the configuration each recommends is trained on the full training set for 100 epochs. The 10{,}000 CIFAR-100 test images are split once into two class-stratified halves of 5{,}000; every selection uses one half and the table reports the other. The analysis uses all five pools of each pipeline, and no recommended configuration diverged. In the three-strategy live experiment, at 5 full-data runs, the ladder leads successive halving by 4.5 points with MTT, in all five pools (one-sided sign test $p = 1/32$, the smallest possible with five pools), and by 2.5 points with WMDD; at 15 runs, the leads shrink to 2.0 and 0.8 points, as more full-data runs also let successive halving approach the best configuration.

\begin{table}[!htbp]
  \centering
  \caption{\textbf{Live run of the ladder on CIFAR-100.} Mean test-half accuracy (\%) of the recommended configuration over five pools of 300 new configurations; in parentheses, its regret (points) against the best test-half accuracy among the configurations of the same pool that any strategy trained for 100 epochs (not against all 300). Budgets in full-data 100-epoch runs, distilled evaluations included. Last column: pools in which the ladder is ahead of / tied with / behind successive halving.}
  \label{tab:live_ladder}
  \small
  \setlength{\tabcolsep}{4pt}
  \begin{tabular}{llcccc}
    \toprule
    Pipeline & Budget & Random search & Successive halving & Ladder & Ladder vs.\ SH \\
    \midrule
    MTT (ConvNet)        & 5  & 52.64 (7.45) & 55.30 (4.79) & \textbf{59.77} (0.32) & 5 / 0 / 0 \\
                         & 15 & 55.99 (4.10) & 58.10 (2.00) & \textbf{60.09} (0.00) & 4 / 1 / 0 \\
    \midrule
    WMDD (ResNet-18, KD) & 5  & 68.70 (6.91) & 72.14 (3.47) & \textbf{74.59} (1.02) & 4 / 0 / 1 \\
                         & 15 & 71.72 (3.88) & 74.58 (1.03) & \textbf{75.40} (0.21) & 3 / 1 / 1 \\
    \bottomrule
  \end{tabular}
\end{table}

\section{What a Reported Accuracy Depends On}
\label{app:reporting}
\begin{figure*}[!htbp]
  \centering
  \includegraphics[width=\linewidth]{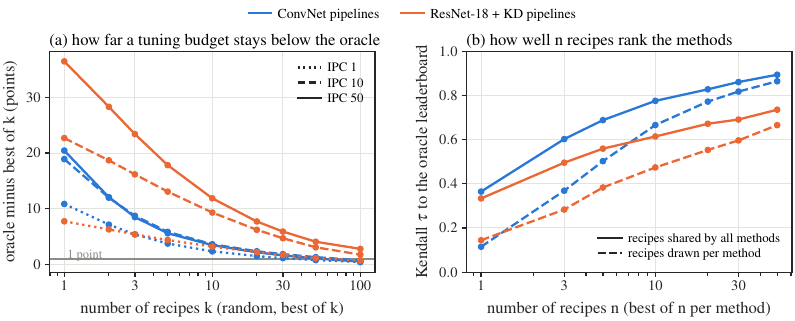}
  \caption{\textbf{What a reported accuracy depends on.} A recipe is one sampled training configuration. (a)~Accuracy lost against the best of all 300 recipes when only the best of $k$ random recipes is reported. (b)~Agreement (Kendall's $\tau$) between a leaderboard built from the best of $n$ recipes per method and the leaderboard with every method fully tuned, with the recipes shared by all methods or drawn separately for each.}
  \label{fig:reporting}
\end{figure*}

Figure~\ref{fig:reporting} gives the evidence behind the reporting protocol of Section~\ref{sec:reporting}, from the HPO runs of Section~\ref{sec:insights}. The best of 30 random recipes is about half as far below the best of all 300 as the best of 10, and a single recipe shared by all methods ranks them at a Kendall's $\tau$ of 0.3 to 0.4, against 0.1 when each method is scored under its own recipe.

\clearpage
\section{Additional Controls for Hyperparameter Search}
\label{app:rebuttal_controls}

\begin{table}[!htbp]
\centering
\caption{\textbf{Sensitivity to the four ImageNet-1K exclusions.} In this separate IPC-50 control, we pool the three trial seeds. The 60-pair ranking includes every pair with finite final accuracies. The restricted ranking uses 56 pairs. In the four excluded pairs, only the full-data run used mixed precision and ended early with non-finite loss and 0.1\% accuracy. The three top-ten metrics are recomputed within each population.}
\label{tab:population_sensitivity}
\small
\begin{tabular*}{\linewidth}{@{\extracolsep{\fill}}lrrrrr@{}}
\toprule
Method & Pairs & $\rho$ & NDCG@10 & Overlap@10 & MRR@10 \\
\midrule
CV-DD    & 56 & 0.675 & 0.922 & 0.70 & 0.254 \\
         & 60 & 0.440 & 0.700 & 0.50 & 0.224 \\
G-VBSM   & 56 & 0.658 & 0.921 & 0.70 & 0.254 \\
         & 60 & 0.421 & 0.656 & 0.60 & 0.238 \\
SRe$^2$L & 56 & 0.649 & 0.953 & 0.70 & 0.255 \\
         & 60 & 0.419 & 0.695 & 0.50 & 0.224 \\
WMDD     & 56 & 0.673 & 0.959 & 0.70 & 0.255 \\
         & 60 & 0.436 & 0.655 & 0.60 & 0.232 \\
\bottomrule
\end{tabular*}
\par\smallskip
\parbox{\linewidth}{\footnotesize The viability diagnostic uses full-data final accuracy $\geq 2/C$ for $C$ classes. Both ImageNet-1K populations give the same 46 viable pairs. On ImageNette, 249 of 300 full-data runs met the accuracy threshold. Across eight method/IPC settings, mean within-seed $\rho$ ranges from 0.546 to 0.856 over all pairs and from 0.335 to 0.785 over viable pairs. Across 34 CIFAR and Tiny-ImageNet settings, excluding pairs with non-finite full-data loss changes median $\rho$ from 0.856 to 0.867. The absolute change is at most 0.05 in all 34 settings.}
\end{table}

\begin{table}[!htbp]
\centering
\caption{\textbf{Architecture and supervision in HPO.} Spearman's $\rho$ compares the proxy ranking after 350 epochs with the full-data ranking for the same evaluation architecture. (a) We average within-seed correlations over three seeds. Each IPC-50 setting has 300 proxy runs and 299 or 300 paired full-data results. KD uses each method's teacher. (b) Only the teacher checkpoint varies across four teachers for each of 300 configurations on CIFAR-10 SRe$^2$L images at IPC~50 with a ResNet-18 student.}
\label{tab:cross_arch_hpo}
\small
\begin{tabular*}{\linewidth}{@{\extracolsep{\fill}}llcccc@{}}
\toprule
\multicolumn{6}{@{}l}{\textit{(a) Cross-architecture HPO}} \\
& & \multicolumn{2}{c}{CIFAR-10 $\rho$} & \multicolumn{2}{c}{CIFAR-100 $\rho$} \\
\cmidrule(lr){3-4}\cmidrule(l){5-6}
Construction $\to$ evaluation & Method & Hard & KD & Hard & KD \\
\midrule
ConvNet $\to$ ResNet-18 & DSA & 0.816 & --- & 0.857 & --- \\
                       & MTT & 0.834 & --- & 0.901 & --- \\
ResNet-18 $\to$ ConvNet & CV-DD & 0.526 & 0.573 & 0.628 & 0.674 \\
                       & G-VBSM & 0.429 & 0.532 & 0.728 & 0.740 \\
                       & SRe$^2$L & 0.529 & 0.647 & 0.708 & 0.793 \\
\bottomrule
\end{tabular*}
\par\smallskip
\begin{tabular*}{\linewidth}{@{\extracolsep{\fill}}lr@{}}
\toprule
\multicolumn{2}{@{}l}{\textit{(b) Teacher checkpoint on fixed images}} \\
Teacher & $\rho$ \\
\midrule
SRe$^2$L & 0.721 \\
ResNet-18 (10 epochs) & 0.698 \\
CV-DD & 0.698 \\
G-VBSM & 0.652 \\
\midrule
Hard-label reference & 0.730 \\
\bottomrule
\end{tabular*}
\par\smallskip
\parbox{\linewidth}{\footnotesize Across the four teachers, $\rho$ against the full-data ranking ranges from 0.652 to 0.721. The six pairwise correlations between teacher-induced rankings range from 0.940 to 0.958 (mean 0.949). Across 34 settings, mean $\rho$ is 0.0025 lower with hard labels than with KD (higher in 14 settings and lower in 20). At IPC 50, the hard-label and KD rankings correlate at 0.75--0.90. On CIFAR-10 at IPC~50, the best accuracies with hard labels range from 30\% to 42\%, compared with 51\% to 71\% with KD.}
\end{table}

\clearpage
\begin{table}[!htbp]
\centering
\caption{\textbf{FreD-TM HPO consistency by training budget on CIFAR-100.} At each budget, we report mean within-trial Spearman correlation against the CIFAR-100 full-data ConvNet ranking over 299 paired candidates.}
\label{tab:fred_hpo_budgets}
\small
\begin{tabular*}{\linewidth}{@{\extracolsep{\fill}}rrrrrr@{}}
\toprule
Proxy epochs & IPC 10 & IPC 50 & Proxy epochs & IPC 10 & IPC 50 \\
\midrule
50  & 0.779 & 0.824 & 300 & 0.854 & 0.887 \\
100 & 0.793 & 0.886 & 350 & 0.858 & 0.883 \\
150 & 0.824 & 0.900 & 400 & 0.856 & 0.874 \\
200 & 0.832 & 0.904 & 450 & 0.848 & 0.871 \\
250 & 0.847 & 0.904 & 500 & 0.845 & 0.849 \\
\bottomrule
\end{tabular*}
\end{table}

\begin{table}[!htbp]
\centering
\caption{\textbf{Sensitivity of the proxy shortlist to candidate exclusion.} We use the recorded runs from 26 CIFAR settings at IPC 50 and 350 epochs (three trials each). For each exclusion, we remove candidates meeting the condition on either side and select the ten highest-ranked remaining proxy candidates. Loss is the difference in full-data accuracy between the original full-pool winner and the best of these ten, in percentage points.}
\label{tab:shortlist_sensitivity}
\small
\begin{tabular*}{\linewidth}{@{\extracolsep{\fill}}lrrrr@{}}
\toprule
 & Winner & Mean & Median & Trials with \\
Candidates excluded & excluded & loss & loss & loss $>2$ \\
\midrule
None & 0/78 & 0.32 & 0.00 & 0/78 \\
ASGD with omitted sampled decay & 0/78 & 0.32 & 0.00 & 0/78 \\
All ASGD & 0/78 & 0.32 & 0.00 & 0/78 \\
Constant warm-up with fractional milestone & 8/78 & 0.44 & 0.00 & 4/78 \\
All ASGD or such a warm-up & 8/78 & 0.42 & 0.00 & 4/78 \\
\bottomrule
\end{tabular*}
\end{table}

\begin{table}[!htbp]
\centering
\caption{\textbf{Matched proxy ladders on CIFAR-100.} Mean held-out accuracy (\%) over five pools of 300 configurations, with disjoint 5,000-image sets for selection and evaluation. $B$ is the search budget in units of a 100-epoch full-data run. The random-real ladder averages three subset seeds. The two ResNet-18 ladders share the SRe$^2$L teacher and promotion rule. Both ConvNet ladders use hard labels.}
\label{tab:matched_proxy_ladders}
\small
\begin{tabular*}{\linewidth}{@{\extracolsep{\fill}}lrrrrr@{}}
\toprule
& & \multicolumn{2}{c}{Full-data search} & \multicolumn{2}{c}{Proxy ladder} \\
\cmidrule(lr){3-4}\cmidrule(l){5-6}
Pipeline & $B$ & Random & Successive halving & Distilled & Random real \\
\midrule
ResNet-18 (WMDD) &  5 & 68.70 & 72.14 & 74.59 & 74.65 \\
                 & 15 & 71.72 & 74.58 & 75.40 & 75.67 \\
ConvNet (MTT)    &  5 & 52.64 & 55.30 & 59.77 & 59.70 \\
                 & 15 & 55.99 & 58.10 & 60.09 & 60.09 \\
\bottomrule
\end{tabular*}
\par\smallskip
\parbox{\linewidth}{\footnotesize Relative to the best held-out 100-epoch result reached by either proxy ladder in each ResNet-18 pool, mean regret for WMDD is 1.16 points at $B=5$ and 0.36 at $B=15$.}
\end{table}

\end{document}